%% file: main.tex
\ifx\XeTeXrevision\undefined\pdfoutput=1\fi
\documentclass[10pt,twocolumn,letterpaper]{article}
\usepackage[OT1]{fontenc}
\usepackage[pagenumbers]{cvpr}
\usepackage{graphicx,amsmath,amssymb,booktabs,multirow,xcolor,enumitem}
\usepackage{colortbl,tabularx}
\usepackage{tikz}\usetikzlibrary{arrows.meta,fit,backgrounds,positioning}
\definecolor{gmrowcolor}{RGB}{233,241,251}
\definecolor{gmgaincolor}{RGB}{0,112,74}
\definecolor{gmgainblue}{RGB}{23,74,133}
\definecolor{cvprblue}{rgb}{0.21,0.49,0.74}

\usepackage[pagebackref,breaklinks,colorlinks,allcolors=cvprblue]{hyperref}
\makeatletter
\g@addto@macro{\UrlBreaks}{\do\/\do-\do_\do.\do=\do?\do&\do a\do b\do c\do d\do e\do f\do g\do h\do i\do j\do k\do l\do m\do n\do o\do p\do q\do r\do s\do t\do u\do v\do w\do x\do y\do z\do A\do B\do C\do D\do E\do F\do G\do H\do I\do J\do K\do L\do M\do N\do O\do P\do Q\do R\do S\do T\do U\do V\do W\do X\do Y\do Z\do 0\do 1\do 2\do 3\do 4\do 5\do 6\do 7\do 8\do 9}
\makeatother
\providecommand{\ours}{\textsc{GazeMem}}

\title{GazeMem: Gaze-Guided Object Memory for Long Egocentric Video Question Answering}
\author{Seungjoo Lee$^{1}$ \qquad Ashee B. Bansaal$^{2}$ \qquad Mayank Goel$^{1}$ \qquad Justin Chan$^{1}$\\[4pt]
{\normalsize $^{1}$Carnegie Mellon University \qquad $^{2}$Cornell University}\\[2pt]
{\tt\small \{seungjoolee, mayankgoel, justinchan\}@cmu.edu \qquad ab3235@cornell.edu}}

\begin{document}
\maketitle
\input{sections/00_abstract}
\input{sections/01_intro}
\input{figures/overview}
\input{sections/02_relatedwork}
\input{sections/03_method}
\input{sections/04_experiments}
\input{sections/05_conclusion}
{\small\bibliographystyle{ieeenat_fullname}\bibliography{references}}

\clearpage
\maketitlesupplementary
\appendix
\makeatletter\setlength{\@fptop}{0pt}\setlength{\@fpsep}{14pt}\setlength{\@dblfptop}{0pt}\setlength{\@dblfpsep}{14pt}\makeatother
\widowpenalty=10000\clubpenalty=10000\clubpenalties 3 10000 10000 0
\hyphenation{GazeMem Light-RAG EgoLife-QA Relation-Map Table Tables Figure Figures Section Sections}
\setlength{\textfloatsep}{16pt plus 2pt minus 4pt}\setlength{\dbltextfloatsep}{16pt plus 2pt minus 4pt}
\raggedbottom
\setcounter{table}{0}\setcounter{figure}{0}
\renewcommand{\thetable}{S\arabic{table}}\renewcommand{\thefigure}{S\arabic{figure}}
\renewcommand{\theHtable}{S\arabic{table}}\renewcommand{\theHfigure}{S\arabic{figure}}
\input{sections/06_supplement}
\end{document}

%% file: sections/00_abstract.tex
\begin{abstract}
A wearable assistant could help users recall details from past activities, such as where they left a water bottle, which requires locating relevant object observations within hours or days of video. Existing long-video question answering (QA) systems often rely on clip-level scene descriptions for retrieval, but these can omit individual objects and their details. Tracking and describing every detected object is costly, while the objects relevant to future questions are unknown. We introduce \ours{}, a gaze-guided object memory that augments existing QA systems with detailed object evidence. The wearer's gaze determines which objects receive detailed records. Because a brief look may not reveal an object's state or location, \ours{} tracks selected objects before and after moments of attention to gather complementary views. Describing these views together makes object observations searchable even when scene descriptions omit them, while retained images support inspection of visual details. At question time, \ours{} retrieves relevant object records and supplies them alongside the existing QA system's evidence, without modifying its retrieval or answering model. Across two long egocentric video QA benchmarks, \ours{} improves accuracy on object-related questions by 4.8--16.4 percentage points when integrated with two memory-based QA systems. By using gaze to select which objects receive detailed records, \ours{} matches exhaustive selection in coverage of queried objects while producing 42\% fewer records.

\end{abstract}

%% file: sections/01_intro.tex
\section{Introduction}
\label{sec:intro}

Smart glasses are becoming increasingly common in everyday life~\citep{raybanmeta2025}. Their built-in cameras allow users to capture daily activities from a first-person perspective. Such recordings could enable personal assistants to help users recall details from past experiences. Recent work on long-form egocentric video question answering (QA) has explored this capability using recordings spanning hours or days~\citep{egolife2025,supermemoryvqa2026,worldmm2025,merit2026}.

Many everyday questions concern objects seen or used earlier. Someone searching for a misplaced item may ask, ``Where did I leave my keys?'' While preparing a meal, they may ask, ``Was the milk I bought lactose-free?'' Answering these questions requires more than knowing that an object was present: the assistant must recover details about its appearance, state, or location at a particular moment. A wearable assistant could recover this information from egocentric video, but the relevant moments may be brief and scattered across hours of recording~\citep{egolife2025,supermemoryvqa2026}.

\input{figures/motivation}

To find evidence for such questions in long recordings, recent memory-based video QA systems divide videos into short clips and generate captions for each clip using a vision--language model~\citep{worldmm2025,merit2026}. These captions serve as a \emph{scene memory} for retrieving evidence relevant to a question. However, captions often omit individual objects, making clips containing those objects difficult to retrieve. In Figure~\ref{fig:teaser} (left), the caption describes a board game but omits the phone lying on the game box. Even when a relevant clip is retrieved, its caption may omit the visual details needed to answer the question, while the sampled frames may not capture them. In Figure~\ref{fig:teaser} (right), the caption mentions the bananas on the counter but not how ripe they are.

These omissions motivate a selective object memory that preserves detailed evidence for later questions. The challenge is deciding \emph{which objects to preserve} before future questions reveal which ones matter. Selective approaches based on hand contact miss objects that are only observed, while fixed detector categories restrict which objects can enter memory~\citep{amego2024,videoagentfan2024}. Open-vocabulary detection broadens coverage, but tracking and describing every detected object throughout long recordings can make memory construction computationally expensive. For example, a recent system describes 308{,}244 tracked observations from approximately 52 hours of video~\citep{geb2026}.

We propose \ours{}, a gaze-guided object memory that turns the wearer's attention into retrievable evidence for long egocentric QA. Our approach is motivated by the growing availability of eye tracking in smart glasses, from AR platforms~\citep{qualcommar22024} to emerging consumer devices~\citep{jorjinj92026, qwenglasses2026}. 

 This gaze information provides a cue for selecting which visible objects to preserve in detail, because it provides a direct signal of where the wearer directs visual attention during an activity. People look at objects to guide their actions and check their state, often before reaching for them~\citep{landhayhoe2001,hayhoeballard2005}. People also look at objects to read labels or inspect their appearance without touching them, allowing gaze to capture objects that hand-contact-based selection would miss. This selection follows the wearer's own attention without additional training or explicit instructions about what to remember.

The next challenge is turning brief attention into an informative object record. The frames captured while the wearer looks at an object may not contain enough information to describe it accurately. The wearer may look away while still using it, and one view may reveal its identity while another shows its state or where it is placed. \ours{} therefore tracks each selected object before and after the wearer looks at it, gathering complementary views of its appearance, state, and surroundings. Describing these views makes object details searchable even when scene captions omit them, while retaining the images allows the answering model to inspect visual evidence beyond the descriptions. Because tracking follows an object beyond the gazed moment, it also allows us to retrieve video frames around its last tracked observation, which may reveal where the object was placed or how it was left.

The final challenge is integrating these records with existing QA systems. The object memory must provide access to observations the system's own retrieval misses, while the system retains its scene memory for broader questions about activities and events. \ours{} therefore searches the object memory separately and adds relevant records to the evidence the system has gathered. This plug-and-play design allows the same object records to support different QA systems without modifying their existing scene memories, retrieval procedures, or answering models.

Our evaluation shows that \ours{} improves mean accuracy across three retrieval designs on two long egocentric video QA benchmarks~\citep{supermemoryvqa2026,egolife2025}. Integrating \ours{} into two recent memory-based QA systems~\citep{merit2026,worldmm2025} improves accuracy by 9.7--15.5 percentage points on object-detail questions in SuperMemory-VQA and 4.8--16.4 percentage points on object-related questions in EgoLifeQA. In a controlled selection study, gaze-guided selection matches exhaustive selection in coverage of the objects queried, while producing 42\% fewer records.

Our contributions are:
\begin{itemize}[leftmargin=*,nosep]
\item We introduce gaze-guided memory construction for long egocentric QA, using the wearer's attention to select objects for detailed recording. This selection matches exhaustive selection in coverage of queried objects with 42\% fewer records.
\item We construct searchable object memories by tracking selected objects beyond moments of attention, retaining complementary views and descriptions for detailed retrieval and inspection.
\item We develop a plug-and-play object memory module that augments existing QA systems with object-level evidence, improving object QA across three retrieval designs without modifying their existing pipelines.
\end{itemize}

%% file: figures/motivation.tex
\begin{figure*}[t]
\centering
\includegraphics[width=0.95\textwidth]{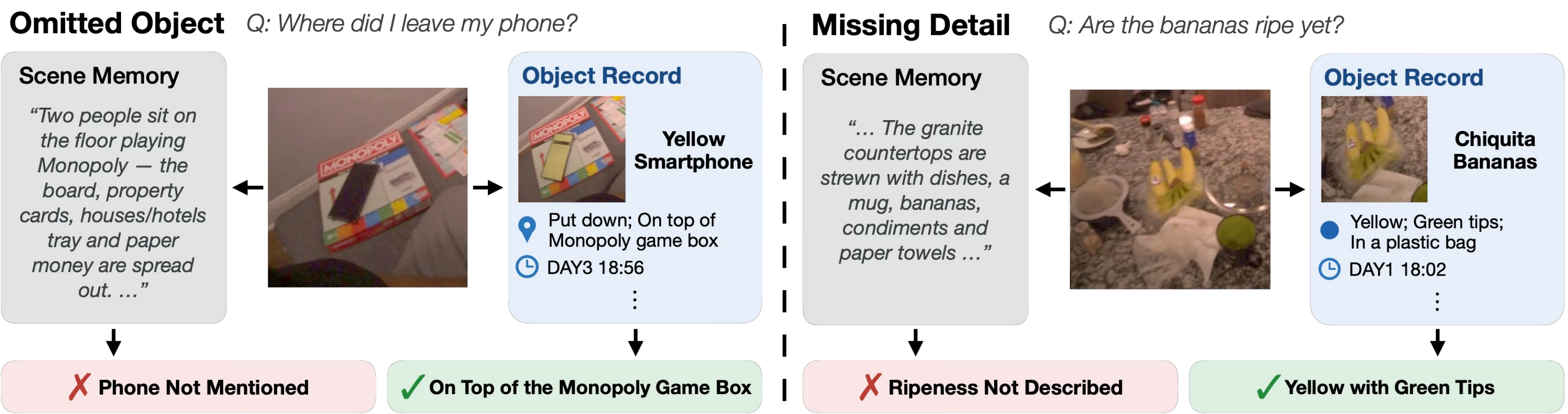}
\caption{Object records preserve information omitted from scene captions. \textbf{Left:} the board-game caption omits the phone, whose location is retained in an object record. \textbf{Right:} the kitchen caption mentions bananas but omits their color, which the object record describes. Both questions are illustrative.}
\label{fig:teaser}
\end{figure*}

%% file: figures/overview.tex
\begin{figure*}[t]
\centering
\includegraphics[width=\textwidth]{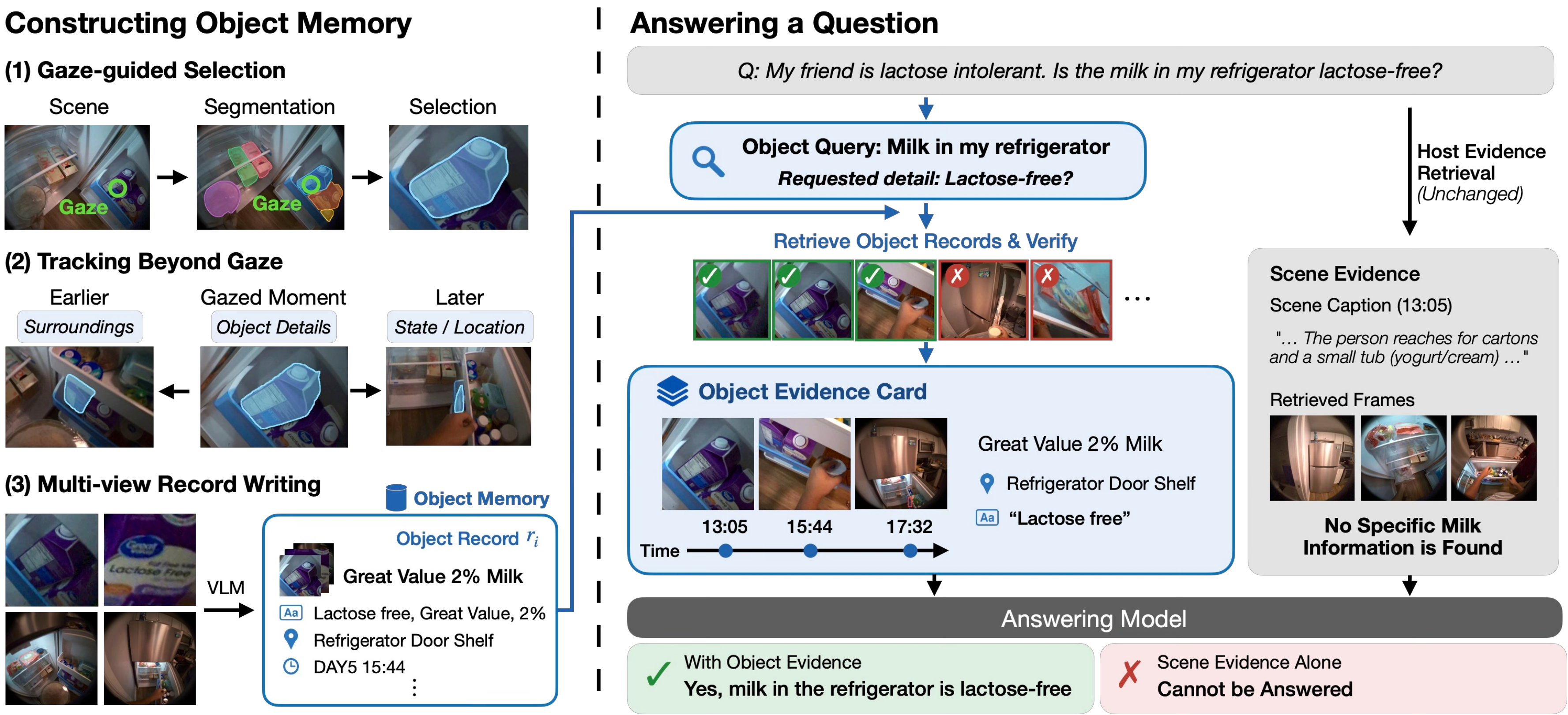}
\caption{Overview of \ours{}. \textbf{Left:} before any question is known, \ours{} (1)~selects the objects that the wearer gazes at, (2)~tracks them to earlier and later views, and (3)~writes a record of each tracked object. \textbf{Right:} for a question, the records of the mentioned objects are retrieved and verified, and the accepted records are given to the host as an object-evidence card beside its own scene evidence. The example question is illustrative and not part of the benchmarks.}
\label{fig:method}
\end{figure*}

%% file: sections/02_relatedwork.tex
\section{Related Work}
\label{sec:related}

\paragraph{Memory for long-video question answering.}
To answer questions over hours or days of video, memory-based QA systems store evidence from recordings and retrieve relevant information for each question. A common approach is to construct scene memories from captions of short clips, sometimes paired with frames or visual features~\citep{m3agent2025,memlife2026,em2mem2026}. EgoRAG~\citep{egolife2025} and Ego-R1~\citep{egor12025} organize captions into temporal hierarchies, while MERIT~\citep{merit2026} and EgoCITE~\citep{egocite2026} index them with multiple retrieval keys. WorldMM~\citep{worldmm2025}, EGAgent~\citep{egagent2026}, and MAGIC-Video~\citep{magicvideo2026} incorporate graphs of entities and relations to support retrieval and reasoning. Although these approaches improve how evidence is organized and retrieved, scene captions may omit individual objects or their attributes needed for later questions. \ours{} complements scene memory with searchable object records that preserve such details.

\paragraph{Object memories.}
Object memories preserve observations of individual objects so that later queries can recover their appearances, attributes, and locations~\citep{esom2024,r4dsg2026}. AMEGO~\citep{amego2024} builds its memory around hand--object interactions and supports searches using an image of the object. However, this interaction-based selection excludes objects observed without being handled~\citep{esom2024,chaudhari2026ledger}. VideoAgent~\citep{videoagentfan2024} provides a database of detected objects, but its closed vocabulary limits the categories represented. Embodied VideoAgent~\citep{embodiedvideoagent2025} and GEB~\citep{geb2026} broaden this coverage through open-vocabulary detection. GEB further links observations of the same physical object across clips into histories with descriptions and images. GEB generates a description for each of 308{,}244 tracked observations from about 52 hours of video. In contrast, \ours{} uses gaze to selectively construct detailed object memories, rather than tracking and describing every object. These object memories complement existing scene memories, providing detailed object-level evidence while preserving the broader activity context available through the original system.

\paragraph{Gaze for question answering and memory.}
Gaze helps wearable assistants interpret references to objects in the surrounding scene. GazeGPT~\citep{gazegpt2024} and G-VOILA~\citep{gvoila2024} combine gaze captured around a spoken query with the current view, allowing the wearer to ask about an object without explicitly naming it. Gaze-based QA benchmarks also examine attention and intent beyond object identification. EgoGazeVQA~\citep{egogazevqa2025} evaluates gaze-guided understanding of attention and action intent, while StreamGaze~\citep{streamgaze2025} evaluates gaze-conditioned reasoning about past observations, current scenes, and future actions in streaming video.

Gaze also guides what information is preserved for later use. Some systems store an image when the wearer requests, using gaze to preserve the region of the scene~\citep{roy2004visualmemory,gazearchive2025}. Aided Eyes~\citep{aidedeyes2010} recognizes pre-registered objects in the region the wearer is looking at and logs their sightings. Recent systems use gaze to guide visual memory compression, retaining more information from attended regions for later retrieval and QA~\citep{memolens2026,epicgaze2026,utopi2026}.  In contrast, \ours{} uses gaze to select objects for dedicated memory records without additional training. By tracking selected objects beyond moments of attention, we preserve complementary views through descriptions and images, supporting object-level retrieval and detailed visual inspection.

%% file: sections/03_method.tex
\section{Method}
\label{sec:method}
\label{sec:method:setup}

\ours{} is a gaze-guided object memory that augments an existing QA system with evidence about individual objects. We refer to this QA system as the \emph{host}. The host has its own scene memory, which it builds from scene captions of the video. \ours{} constructs the object memory in three stages, which are object selection with gaze, tracking, and record writing (Section~\ref{sec:method:looks} and Figure~\ref{fig:method}, left). When a question arrives, \ours{} retrieves the records of the objects that the question mentions, verifies them, and provides them to the host together with their scene context (Section~\ref{sec:method:retrieval} and Figure~\ref{fig:method}, right).

\subsection{Constructing the object memory}
\label{sec:method:looks}
\paragraph{Object selection with gaze.}
The first stage selects the objects that the wearer gazes at. This requires locating objects in the image and associating them with the wearer's gaze. To segment the objects, we use an open-vocabulary segmentation model~\citep{sam3carion2026}, which returns the image regions of the objects that a text or point prompt specifies. We prompt the model on frames sampled at 4\,Hz with generic nouns such as ``object''.

Given these regions, we estimate each object's \emph{gaze dwell time}~\citep{holmqvist2011} to distinguish attended objects from those the gaze briefly passes over. As the wearer or the object moves, its region shifts within the image. We therefore link object regions across frames using optical flow~\citep{farneback2003} and accumulate the time spent looking at each object using the eye tracker's gaze measurements. An object is selected when its dwell time reaches a threshold $\delta$. We set $\delta=50$\,ms, comparable to the minimum fixation durations used in prior eye-tracking studies~\citep{hessels2017i2mc,hooge2022fixation}.

Generic prompts can miss an attended object. When gaze samples remain spatially stable at a location not covered by any detected object region, we point-prompt the model there to obtain an additional object candidate. The added region undergoes the same linking and dwell test. The stage outputs each selected object with its \emph{gazed moment}, defined as the first frame of its qualifying dwell, and its region at that moment. In Figure~\ref{fig:method}, the wearer gazes at a milk carton in the door of the refrigerator.

\paragraph{Tracking.}
\label{sec:method:records}
The gazed moment may not show the information that a question requires about an object, such as its properties or the place where it was left. In Figure~\ref{fig:method}, the gazed moment shows the label of the milk carton at close range, and the earlier and later views show where the carton stands in the refrigerator. The second stage therefore tracks the selected objects with a video segmentation model~\citep{sam2ravi2024} to capture the moments at which this information is visible. Starting from an object's region at its gazed moment, each tracking pass extends backward and forward within a fixed temporal window to bound its cost.

Tracking is not always reliable. In a crowded scene or after an occlusion, the tracker can drift from the object to a neighbouring one~\citep{sam2ravi2024}, and the record would then contain wrong information about the object. We therefore check the identity of the tracked object at regular intervals. Each check computes a visual embedding of the tracked region with an image encoder~\citep{dinov3_2025}. It compares this embedding with the mean embedding of the most recent checks that passed, which allows for gradual changes in the object's appearance. A check fails when the cosine similarity between the two is below a threshold. If several consecutive checks fail, we truncate the track at the last successful check. When repeated gaze selections produce overlapping tracks of the same object, we merge them before record writing.

\paragraph{Record writing.}
A long recording yields thousands of tracks, among which the objects that a question mentions have to be found. The third stage therefore describes each tracked object in text. The description allows the object to be retrieved by a text query, and it later serves as evidence for the answer. A track can contain hundreds of frames, from which we select a small set of views for the description. To capture the identity of the object, we select the views in which the object appears largest and sharpest, since its appearance and printed text are most legible in them. To capture changes in its state and location, we additionally sample views uniformly over the track and near its end.

A vision--language model receives these views and writes a description of the object with separate fields for its name, its appearance, any printed text, its state, and where it was placed or last seen. The stage produces one record $r_i=(d_i,\mathcal V_i,\nu_i)$ per track, containing its description $d_i$, stored views $\mathcal V_i$ with their timestamps, and the end time $\nu_i$ of the latest video clip used to construct the record. We denote the text of field $g$ of the description $d_i$, for example its printed text, by $d_i^{(g)}$.

\subsection{Answering a question}
\label{sec:method:retrieval}
\paragraph{Object queries.}
Given a question, a language model first extracts the objects that the question mentions. For each mentioned object, it writes an object query $u=(a_u,p_u)$. The first part $a_u$ describes the object in the words of the question, and the second part $p_u$ states in one sentence what has to be observed about it. For the question in Figure~\ref{fig:method}, $a_u$ is ``milk in my refrigerator'' and $p_u$ is ``determine from the label whether the milk is lactose-free''. If no object query is extracted, the host answers the question alone.

\paragraph{Record retrieval and verification.}
A long recording often holds several records that match the queried object, and only some of them contain the requested information. One record of the milk carton may describe its cap, whereas another quotes its label. We therefore rank the records by two criteria: (1) how well they match the queried object and (2) how well they match the requested information. To match the object, we compare $a_u$ with the description $d_i$ of the record, and the question $q$ joined with $a_u$ with the description joined with its associated scene captions $c_i$. Questions often refer to an object through the activity around it, which the scene captions describe. To match the requested information, we compare $p_u$ with each field of the description. Only records with $\nu_i\leq\tau$ are available for a question asked at time $\tau$, and for each of them these scores are
\begin{equation}
\begin{aligned}
 m_a(r_i,u) &{}= \tfrac{1}{2}\bigl[\mathrm{sim}(a_u,d_i)+\mathrm{sim}(q\oplus a_u,\,d_i\oplus c_i)\bigr],\\
 m_g(r_i,u) &{}= \mathrm{sim}\bigl(p_u,d_i^{(g)}\bigr),
\end{aligned}
\label{eq:method:match}
\end{equation}
where $\mathrm{sim}$ is the cosine similarity between text embeddings~\citep{qwen3embedding2025} and $\oplus$ joins two texts. Sorting the records by $m_a$ and $m_g$ gives every record $r$ the ranks $\pi_a(r)$ and $\pi_g(r)$, which we combine by weighted reciprocal rank fusion~\citep{cormack2009rrf},
\begin{equation}
 s(r,u)=\frac{\lambda}{\kappa+\pi_a(r)}+(1-\lambda)\sum_{g}\frac{w_g}{\kappa+\pi_g(r)},
\label{eq:method:rank}
\end{equation}
where $\lambda$ is the weight, $\kappa$ is the constant of the fusion, and $w_g$ weights field $g$. The language model identifies what information the question asks for, and we use predefined weights for that request type. For a question about a label, for example, the weights favor printed text. For questions about the latest observation, we prioritize recent records among the strongest matches. We then select up to $K$ records from the resulting order to form the candidate set $\mathcal C_u$.

Different objects can have similar descriptions, and a text match alone therefore does not establish that a record shows the queried object. A vision--language model inspects the stored views of every candidate together with the question and accepts only the records that show the queried object. We denote the accepted records by $\mathcal C_u^{+}\subseteq\mathcal C_u$.

\paragraph{Object evidence.}
\label{sec:method:host}
\label{sec:method:card}
A question may concern different observations of an object or their temporal order, such as where it was last seen. We therefore arrange the accepted records $\mathcal C_u^{+}$ of each queried object into a timeline. Each entry gives the observation time, the object description, and the associated scene caption describing the surrounding activity. These timelines form the \emph{object-evidence card} provided to the host (Figure~\ref{fig:method}, right). The card also includes stored object images, allowing the answering model to inspect visual details that the descriptions omit or misread.

For a question about an object's location, the stored object images may not show enough of the surrounding scene. Because tracking follows the object beyond the gazed moment, we can use its last tracked observation to retrieve nearby frames from the original video. We include these frames in the card to provide additional spatial context, potentially revealing where the object was placed or last seen.

\paragraph{Answering with the host.}
For a question $q$ with answer choices $\Omega_q$, let $\mathcal H_q$ denote the scene evidence that the host retrieves and $F_h$ its answering model. The host alone answers with $F_h(q,\Omega_q,\mathcal H_q)$. With the card $\mathcal P_q$ of \ours{}, it answers with
\begin{equation}
 \hat a=F_h(q,\Omega_q,\mathcal H_q,\mathcal P_q).
\label{eq:method:answer}
\end{equation}
We insert the card's text and images into the host's final answering input using a common format across hosts. The host's original scene memory, retrieval procedure and answering model remain unchanged.

%% file: sections/04_experiments.tex
\section{Experiments}
\label{sec:experiments}
\input{sections/table_supermemory}
\input{sections/table_egolife}

\subsection{Experimental setup}
\label{sec:exp:setup}
\paragraph{Benchmarks.}
We evaluate \ours{} on two long egocentric video benchmarks, EgoLifeQA~\citep{egolife2025} and SuperMemory-VQA~\citep{supermemoryvqa2026}. Both benchmarks formulate all tasks as multiple-choice questions and use QA accuracy as the primary evaluation metric. For SuperMemory-VQA, we also report the answerability F1, which measures how reliably a system decides whether a question can be answered from the recording. The released captions of EgoLifeQA derive from human narration of the video, which is not available in practical use. We therefore also evaluate with automatic captions, which are written by a vision--language model following the procedure of previous work~\citep{merit2026}. The captions of SuperMemory-VQA are automatic as well. Further details are given in the supplement (Section~\ref{app:setup}).

\paragraph{Host QA systems.}
\ours{} augments an existing QA system, which we refer to as its host (Section~\ref{sec:method}). We apply it to three hosts. MERIT~\citep{merit2026} and WorldMM~\citep{worldmm2025} are recent state-of-the-art memory systems for long-video question answering. The third host is a simple dense retrieval system that answers from the ten scene captions most similar to the question. For every host, the object-evidence card (Section~\ref{sec:method:card}) is appended to the final answering request when an object query can be extracted from the question, and the request is left unchanged otherwise.

\paragraph{Baselines.}
We compare against two groups of baselines. The first is the answering model without a memory, which receives either the question alone (Question only) or 256 uniformly sampled frames (Frames only). The second consists of retrieval and memory systems. EgoRAG~\citep{egolife2025}, HippoRAG~2~\citep{hipporag2_2025} and LightRAG~\citep{lightrag2024} retrieve from the scene captions, and Video-RAG~\citep{videorag2025} supplements sampled frames with speech and on-screen text retrieved from the video. For EgoLifeQA, we also list the results reported in prior work.

\paragraph{Implementation details.}
All hosts and baselines answer with Qwen3.5-35B-A3B~\citep{qwen35_2026}, which also writes the object records and verifies the retrieved objects. The object queries are extracted by Claude Opus. Following previous work~\citep{worldmm2025,merit2026}, the automatic captions are generated by GPT-5-mini for each 30-second clip from its frames and speech transcript. We run the answering model twice for each question and report the mean accuracy of the two runs. Following previous work~\citep{magicvideo2026,geb2026}, we test statistical significance with a bootstrap over the questions, and we call a gain significant when its 95\% confidence interval excludes zero. The supplement gives full settings (Sections~\ref{app:setup} and~\ref{app:method}).

\subsection{Main results}
\label{sec:exp:main}
\paragraph{Results on SuperMemory-VQA.}
Table~\ref{tab:main} reports the results on SuperMemory-VQA. \ours{} brings consistent and statistically significant improvements across hosts with different retrieval methods. The gains range from 4.6 points for MERIT to 14.6 points for dense retrieval. MERIT is the strongest host, and with \ours{} it achieves the best accuracy in the table at 64.0\%. Both MERIT and WorldMM already supply the answering model with source frames of the clips they retrieve. Their gains therefore indicate that the object memory contributes evidence that state-of-the-art scene memories do not provide even when they return the video frames themselves.

The gains are most pronounced on Visual Recall (VR), where the hosts improve by 9.7 to 29.1 points, which demonstrates the particular effectiveness of \ours{} on questions that demand fine-grained visual memory. The improvement extends to Object Location (OL) and In-Context Retrieval (ICR) for every host, with 5.6 to 17.5 points on OL, and to Timeline Reconstruction (TR) for MERIT and dense retrieval. These gains show that the object memory supports questions about when and where objects were observed, in addition to questions about their visual details. The accuracy on Conversational Memory (CM) and Intent Recall (IR) remains largely unchanged. Both types concern speech, and only 12\% of their questions mention an object and thus receive a card.

\ours{} also raises the answerability F1 of every host (last column of Table~\ref{tab:main}), for example from 84.1 to 86.7 for MERIT. This indicates that the additional object evidence also improves the host's ability to distinguish answerable from unanswerable questions.

\paragraph{Results on EgoLifeQA.}
Table~\ref{tab:egolife} reports the results on EgoLifeQA. \ours{} again improves every host, with both caption sources. With the released captions, MERIT with \ours{} reaches 72.3\%, on par with the 72.0\% of GEB~\citep{geb2026}, the best published result. However, GEB builds an exhaustive object memory of 308{,}244 observations for the same week, whereas \ours{} stores only 85{,}617 records (28\%). This comparison illustrates the more selective construction of \ours{}'s object memory, although the two systems use different memory representations.

Consistent with the results on SuperMemory-VQA, the gains are most pronounced on EntityLog (EL), the object-centric question type, on which \ours{} improves MERIT and WorldMM by 4.8 to 16.4 points. Notably, every published system in the table scores lower on EL than overall. \ours{} is therefore most effective where existing memory systems are weakest. With the automatic captions, \ours{} improves MERIT and WorldMM by 4.8 and 16.4 points on EL, and by 1.1 and 4.6 points overall.

\subsection{Analysis of the gains}
\label{sec:exp:where}
\input{figures/hit_rate}

\input{sections/table_objectquery}

\paragraph{The gain is larger on questions with an object query.}
\ours{} adds a card only when an object query can be extracted from the question, which is the case for 723 of the 1{,}023 SuperMemory-VQA questions and 281 of the 500 EgoLifeQA questions. On these questions, the gains are larger than over all questions (Table~\ref{tab:objq}), for example 6.6 against 4.6 points for MERIT on SuperMemory-VQA. Without \ours{}, every host answers these questions less accurately than the other questions, and \ours{} narrows this gap in every setting.

\paragraph{\ours{} raises the evidence hit rate.}
Following MERIT~\citep{merit2026}, we measure the evidence hit rate, which counts a question as a hit when a retrieved clip or an entry of the card lies within 60 seconds of the annotated evidence. Figure~\ref{fig:hit} shows that \ours{} consistently raises the hit rate of every host on both benchmarks, by 6.5 to 18.1 points. The answering model therefore receives the annotated evidence for more questions.

\subsection{Ablation studies}
\label{sec:exp:ablations}
\input{sections/table_ablation}

\paragraph{More scene evidence does not reproduce the gain.}
The card adds text and images to the answering input, and a host might improve simply because it receives more evidence. We test this by replacing the object-evidence card with additional relevant scene captions and video frames, using a comparable amount of text and images (Table~\ref{tab:ablation}). On the 723 SuperMemory-VQA questions that receive a card, this additional scene evidence lowers the accuracy of MERIT by 2.6 points, whereas \ours{} raises it by 6.6 points. We also regenerate the scene captions with more detail, which does not improve overall accuracy either (supplement, Table~\ref{tab:detailed}). The gain therefore comes from giving the host the right evidence and not from giving it more evidence.

\paragraph{Object descriptions and visual evidence provide complementary benefits.}
Table~\ref{tab:ablation} examines the contributions of different components of the object-evidence card. We first provide the observation times and associated scene captions of the retrieved object records (scene context), then progressively add object descriptions and visual evidence. Adding object descriptions improves accuracy on detail questions by 14.9 points over scene context alone, but provides little improvement on location questions. Adding visual evidence to the card further improves location accuracy by 4.7 points. These results highlight the value of preserving both detailed descriptions and visual context, as different questions require different aspects of an object's observations.

\paragraph{\ours{} provides more compact evidence than the host's video frames.}
Recent memory-based QA systems pass retrieved video frames alongside scene captions to the answering model, which can dominate the prompt length. On SuperMemory-VQA, for example, MERIT sends nearly one hundred frames per question, accounting for most of its answering prompt tokens. We examine whether \ours{} can supply the needed evidence more compactly by removing MERIT's video frames and providing \ours{} in their place. On the 723 questions with an object query, MERIT without its video frames reaches 59.9\% when paired with \ours{}, significantly outperforming MERIT alone with all of its frames (56.4\%) while using about one fifth as many prompt tokens in the answering request (11.0k versus 52.5k, supplement Table~\ref{tab:frames}). \ours{} therefore provides the evidence for these questions far more compactly than the host's video frames.

\paragraph{Tracking preserves richer object information.}
To assess what tracking adds, we write every record of SuperMemory-VQA again from the gazed frame alone and compare the descriptions. With the tracked views, the descriptions more often quote printed text (18.2\% versus 8.8\%), describe a change of state such as the object being carried or put down (23.7\% versus 0.9\%), and name the surface on which the object rests (11.4\% versus 0.2\%). A single gazed frame rarely shows what happens to an object afterwards, whereas the tracked views record it. Tracked records also yield better answers, outperforming records from the gazed frame alone by 2.8 to 4.8 points across hosts on questions with an object query (supplement, Table~\ref{tab:tracking}).

\subsection{Effect of gaze selection}
\label{sec:exp:controls}
\paragraph{Compared selection rules.}
We compare gaze with four alternative selection rules, namely hand contact~\citep{shan2020hands}, the centre of the camera image (head-centre), a random image point, and exhaustive selection, which keeps every segmented object. For each rule, we build an object memory from the same 3.5 hours of SuperMemory-VQA video with the same tracker and record writer. We then use an LLM judge to check whether each memory has a record of the objects mentioned in 250 sampled questions, with two authors manually verifying a subset (supplement, Section~\ref{app:setup}). Figure~\ref{fig:selection} reports coverage as the percentage of objects with a record, computed over the 135 objects that are visible in the video at the time of the annotated evidence.

\input{figures/selection}

\paragraph{Gaze matches exhaustive coverage with fewer records.}
The gaze memory and the exhaustive memory both cover 86.7\% of the objects, but the gaze memory holds 42\% fewer records (Figure~\ref{fig:selection}). Selection at the image centre or at a random point is less effective. The hand-contact memory covers 64.4\%, because it contains only objects that the wearer handles. However, the gaze memory also contains objects that the wearer only looks at and never touches. Moreover, when the exhaustive memory is reduced to 1{,}000 records, selecting records by gaze outperforms reductions based on random sampling, longest visibility, visual saliency, and image centre by 4.7 to 5.3 points on average across the three hosts (supplement, Table~\ref{tab:budget-answers}). These results demonstrate that the wearer's gaze is an effective and efficient cue for selecting the objects to remember.

\input{figures/gaze_only}

\paragraph{Qualitative examples.}
Figure~\ref{fig:gazeonly} illustrates how gaze selects objects beyond the wearer's own hand interactions. While walking, the wearer notices a parked bicycle and a leasing sign in the surrounding environment. Looking into a closet or under a sink brings attention to a boxed air fryer or a fire extinguisher. During food preparation, attention extends to a container used by another person and an ingredient bag observed while the wearer handles nearby spices. Later, the wearer may want to recall what the leasing sign said, where the air fryer was stored, or how another person used the container during food preparation.  \mbox{\ours{}}~preserves detailed object observations before future questions are known, supporting recall of both the wearer's surroundings and other people's activities.

\label{sec:exp:joint}

%% file: sections/table_supermemory.tex
\providecolor{gmgainblue}{RGB}{23,74,133}%
\providecommand{\gmgrp}[1]{\textit{#1}}%
\providecommand{\gmours}{\hspace{0.9em}+\,\ours{}}%
\providecommand{\gmind}{\hspace{0.55em}}%
\providecommand{\gmsup}[1]{\raisebox{0.62ex}{\fontsize{5.8}{6}\selectfont\textcolor{gmgainblue}{\,#1}}}%
\begin{table*}[t]
\centering\footnotesize
\setlength{\tabcolsep}{0pt}\renewcommand{\arraystretch}{1.1}
\caption{\textbf{Results on SuperMemory-VQA.} Accuracy (\%) by question type (VR Visual Recall, OL Object Location, ICR In-Context Retrieval, TR Timeline Reconstruction, CM Conversational Memory, IR Intent Recall) and over all questions, with the answerability F1 of the benchmark (Ans.~F1). A superscript gives the gain over the same host alone, with an asterisk when it is statistically significant. Bold marks the best result in each column. Baselines with $^{\ddagger}$ answer once per question.}
\label{tab:main}
\scalebox{0.95}{%
\begin{tabular}[t]{@{}p{0.170\textwidth}w{l}{0.080\textwidth}w{l}{0.080\textwidth}w{l}{0.080\textwidth}w{l}{0.080\textwidth}w{l}{0.080\textwidth}w{l}{0.100\textwidth}w{l}{0.085\textwidth}w{l}{0.100\textwidth}@{}}
\toprule
 & \multicolumn{6}{@{}l}{\gmind\textbf{Accuracy by question type}} & \multicolumn{2}{@{}l}{\gmind\textbf{All questions}} \\
\cmidrule(l{0.4em}r{0.025\textwidth}){2-7}\cmidrule(l{0.4em}){8-9}
 & \gmind \textbf{VR} & \gmind \textbf{OL} & \gmind \textbf{ICR} & \gmind \textbf{TR} & \gmind \textbf{CM} & \gmind \textbf{IR} & \gmind \textbf{Accuracy} & \gmind \textbf{Ans.~F1} \\
\midrule
\multicolumn{9}{@{}l}{\gmgrp{Baselines}} \\
Question only$^{\ddagger}$ & \gmind 24.6 & \gmind 28.2 & \gmind 16.6 & \gmind 16.9 & \gmind 25.1 & \gmind 20.3 & \gmind 22.4 & \gmind 0.5 \\
EgoRAG~\citep{egolife2025} & \gmind 23.7 & \gmind 30.6 & \gmind 19.5 & \gmind 23.6 & \gmind 38.5 & \gmind 37.8 & \gmind 29.1 & \gmind 26.6 \\
HippoRAG~2~\citep{hipporag2_2025} & \gmind 30.9 & \gmind 33.5 & \gmind 25.1 & \gmind 32.4 & \gmind 55.7 & \gmind 43.6 & \gmind 37.0 & \gmind 50.7 \\
LightRAG~\citep{lightrag2024}$^{\ddagger}$ & \gmind 33.1 & \gmind 34.5 & \gmind 30.2 & \gmind 40.1 & \gmind 62.8 & \gmind 53.4 & \gmind 42.1 & \gmind 62.9 \\
Frames only$^{\ddagger}$ & \gmind 40.0 & \gmind 41.7 & \gmind 41.4 & \gmind 43.7 & \gmind 44.8 & \gmind 56.1 & \gmind 44.3 & \gmind 77.9 \\
Video-RAG~\citep{videorag2025}$^{\ddagger}$ & \gmind 37.1 & \gmind 33.0 & \gmind 40.8 & \gmind 43.0 & \gmind 66.1 & \gmind 63.5 & \gmind 46.7 & \gmind 78.4 \\
\midrule
\multicolumn{9}{@{}l}{\gmgrp{Hosts, alone and with \ours{}}} \\
Dense retrieval & \gmind 31.4 & \gmind 35.0 & \gmind 28.7 & \gmind 40.1 & \gmind 60.1 & \gmind 47.6 & \gmind 40.4 & \gmind 58.2 \\
\rowcolor{gmrowcolor}\gmours & \gmind 60.6\gmsup{+29.1*} & \gmind 52.4\gmsup{+17.5*} & \gmind 50.0\gmsup{+21.3*} & \gmind 56.7\gmsup{+16.5*} & \gmind 60.9\gmsup{+0.8} & \gmind 48.3\gmsup{+0.7} & \gmind 54.9\gmsup{+14.6*} & \gmind 78.1\gmsup{+19.9*} \\
WorldMM~\citep{worldmm2025} & \gmind 45.4 & \gmind 46.6 & \gmind 48.5 & \gmind 53.5 & \gmind 66.7 & \gmind 64.5 & \gmind 53.9 & \gmind 79.7 \\
\rowcolor{gmrowcolor}\gmours & \gmind 60.9\gmsup{+15.5*} & \gmind 54.6\gmsup{+8.0*} & \gmind 55.3\gmsup{+6.8*} & \gmind 52.1\gmsup{$-$1.4} & \gmind 66.7\gmsup{+0.0} & \gmind \textbf{66.9}\gmsup{+2.4*} & \gmind 59.4\gmsup{+5.5*} & \gmind 84.2\gmsup{+4.5*} \\
MERIT~\citep{merit2026} & \gmind 56.0 & \gmind 55.6 & \gmind 54.4 & \gmind 57.4 & \gmind \textbf{67.5} & \gmind 65.9 & \gmind 59.3 & \gmind 84.1 \\
\rowcolor{gmrowcolor}\gmours & \gmind \textbf{65.7}\gmsup{+9.7*} & \gmind \textbf{61.2}\gmsup{+5.6*} & \gmind \textbf{61.2}\gmsup{+6.8*} & \gmind \textbf{62.7}\gmsup{+5.3} & \gmind \textbf{67.5}\gmsup{+0.0} & \gmind 65.9\gmsup{+0.0} & \gmind \textbf{64.0}\gmsup{+4.6*} & \gmind \textbf{86.7}\gmsup{+2.6*} \\
\bottomrule
\end{tabular}}
\end{table*}

%% file: sections/table_egolife.tex
\providecolor{gmgainblue}{RGB}{23,74,133}%
\providecommand{\gmgrp}[1]{\textit{#1}}%
\providecommand{\gmours}{\hspace{0.9em}+\,\ours{}}%
\providecommand{\gmind}{\hspace{0.55em}}%
\providecommand{\gmsup}[1]{\raisebox{0.62ex}{\fontsize{5.8}{6}\selectfont\textcolor{gmgainblue}{\,#1}}}%
\begin{table}[t]
\centering\footnotesize
\setlength{\tabcolsep}{0pt}\renewcommand{\arraystretch}{1.1}
\caption{\textbf{Results on EgoLifeQA} with the released and the automatic captions. Accuracy (\%) on EntityLog (EL) and on all questions. $^{\dagger}$~Result reported in prior work. Notation as in Table~\ref{tab:main}.}
\label{tab:egolife}
\resizebox{\columnwidth}{!}{%
\begin{tabular}[t]{@{}p{10.0em}p{6.2em}w{l}{4.4em}w{l}{4.1em}w{l}{4.4em}w{l}{4.1em}@{}}
\toprule
 & & \multicolumn{2}{@{}l}{\gmind\textbf{Released}} & \multicolumn{2}{@{}l}{\gmind\textbf{Automatic}} \\
\cmidrule(l{0.4em}r{0.6em}){3-4}\cmidrule(l{0.4em}){5-6}
 & \smash{\shortstack[l]{\textbf{Answering}\\\textbf{model}}} & \gmind \textbf{EL} & \gmind \textbf{All} & \gmind \textbf{EL} & \gmind \textbf{All} \\
\midrule
\multicolumn{6}{@{}l}{\gmgrp{Answering model without memory}} \\
Question only$^{\ddagger}$ & Qwen3.5-35B & \gmind 21.6 & \gmind 26.8 & \gmind 21.6 & \gmind 26.8 \\
Frames only$^{\ddagger}$ & Qwen3.5-35B & \gmind 39.2 & \gmind 38.0 & \gmind 39.2 & \gmind 38.0 \\
Frames only$^{\dagger}$ & GPT-5 & \gmind 47.2 & \gmind 48.6 & \gmind -- & \gmind -- \\
Frames + captions~\citep{geb2026}$^{\dagger}$ & Qwen3.5-35B & \gmind 43.2 & \gmind 49.0 & \gmind -- & \gmind -- \\
\midrule
\multicolumn{6}{@{}l}{\gmgrp{Retrieval and memory systems}} \\
Video-RAG~\citep{videorag2025}$^{\ddagger}$ & Qwen3.5-35B & \gmind 35.2 & \gmind 39.6 & \gmind 35.2 & \gmind 39.6 \\
EgoRAG~\citep{egolife2025} & Qwen3.5-35B & \gmind 38.8 & \gmind 44.0 & \gmind 35.6 & \gmind 37.5 \\
EgoRAG~\citep{egolife2025}$^{\dagger}$ & GPT-5 & \gmind 40.0 & \gmind 52.0 & \gmind -- & \gmind -- \\
Video-RAG~\citep{videorag2025}$^{\dagger}$ & GPT-5 & \gmind 49.6 & \gmind 55.4 & \gmind -- & \gmind -- \\
HippoRAG~2~\citep{hipporag2_2025} & Qwen3.5-35B & \gmind 56.4 & \gmind 58.9 & \gmind 48.4 & \gmind 47.6 \\
HippoRAG~2~\citep{hipporag2_2025}$^{\dagger}$ & GPT-5 & \gmind 48.8 & \gmind 59.6 & \gmind -- & \gmind -- \\
WorldMM~\citep{worldmm2025}$^{\dagger}$ & GPT-5 & \gmind 62.4 & \gmind 65.6 & \gmind -- & \gmind -- \\
MAGIC-Video~\citep{magicvideo2026}$^{\dagger}$ & Qwen3.5-Flash & \gmind 67.2 & \gmind 67.6 & \gmind -- & \gmind -- \\
MERIT~\citep{merit2026}$^{\dagger}$ & GPT-5 & \gmind 67.2 & \gmind 71.2 & \gmind -- & \gmind -- \\
GEB~\citep{geb2026}$^{\dagger}$ & Qwen3.5-35B & \gmind 70.4 & \gmind 72.0 & \gmind -- & \gmind -- \\
\midrule
\multicolumn{6}{@{}l}{\gmgrp{Hosts, alone and with \ours{}}} \\
Dense retrieval & Qwen3.5-35B & \gmind 58.4 & \gmind 62.2 & \gmind 52.4 & \gmind 49.6 \\
\rowcolor{gmrowcolor}\gmours &  & \gmind 63.2\gmsup{+4.8} & \gmind 63.9\gmsup{+1.7} & \gmind 55.6\gmsup{+3.2} & \gmind 50.3\gmsup{+0.7} \\
WorldMM~\citep{worldmm2025} & Qwen3.5-35B & \gmind 53.6 & \gmind 62.6 & \gmind 40.0 & \gmind 51.4 \\
\rowcolor{gmrowcolor}\gmours &  & \gmind 66.4\gmsup{+12.8*} & \gmind 66.8\gmsup{+4.2*} & \gmind 56.4\gmsup{+16.4*} & \gmind 56.0\gmsup{+4.6*} \\
MERIT~\citep{merit2026} & Qwen3.5-35B & \gmind 64.8 & \gmind 71.8 & \gmind 56.0 & \gmind 57.7 \\
\rowcolor{gmrowcolor}\gmours &  & \gmind \textbf{71.6}\gmsup{+6.8*} & \gmind \textbf{72.3}\gmsup{+0.5} & \gmind \textbf{60.8}\gmsup{+4.8*} & \gmind \textbf{58.8}\gmsup{+1.1} \\
\bottomrule
\end{tabular}}
\end{table}

%% file: figures/hit_rate.tex
\begin{figure}[t]
\centering
\includegraphics[width=\columnwidth]{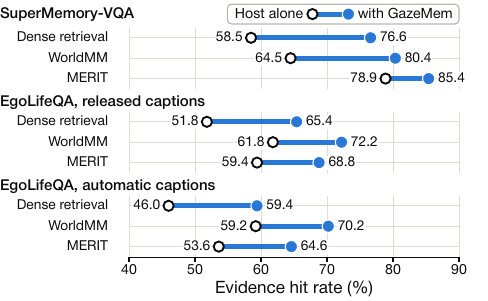}
\caption{\textbf{Evidence hit rate} (\%) of each host alone and with \ours{}. Every gain is statistically significant.}
\label{fig:hit}
\end{figure}

%% file: sections/table_objectquery.tex
\providecolor{gmgainblue}{RGB}{23,74,133}%
\providecommand{\gmgrp}[1]{\textit{#1}}%
\providecommand{\gmours}{\hspace{0.9em}+\,\ours{}}%
\providecommand{\gmind}{\hspace{0.55em}}%
\providecommand{\gmsup}[1]{\raisebox{0.62ex}{\fontsize{5.8}{6}\selectfont\textcolor{gmgainblue}{\,#1}}}%
\begin{table}[t]
\centering\footnotesize
\setlength{\tabcolsep}{0pt}\renewcommand{\arraystretch}{1.1}
\caption{\textbf{Questions with an object query.} Accuracy (\%) on the questions that receive a card (Query) and on the other questions (Other), whose answers do not change. Notation as in Table~\ref{tab:main}.}
\label{tab:objq}
\resizebox{\columnwidth}{!}{%
\begin{tabular}[t]{@{}p{7.2em}w{l}{4.9em}w{l}{3.9em}w{l}{4.9em}w{l}{3.9em}w{l}{4.9em}w{l}{3.9em}@{}}
\toprule
 & \multicolumn{2}{@{}l}{\gmind\shortstack[l]{\textbf{SuperMemory-}\\\textbf{VQA}}} & \multicolumn{2}{@{}l}{\gmind\shortstack[l]{\textbf{EgoLifeQA}\\\textbf{released}}} & \multicolumn{2}{@{}l}{\gmind\shortstack[l]{\textbf{EgoLifeQA}\\\textbf{automatic}}} \\
\cmidrule(l{0.4em}r{0.6em}){2-3}\cmidrule(l{0.4em}r{0.6em}){4-5}\cmidrule(l{0.4em}){6-7}
 & \gmind \textbf{Query} & \gmind \textbf{Other} & \gmind \textbf{Query} & \gmind \textbf{Other} & \gmind \textbf{Query} & \gmind \textbf{Other} \\
\midrule
Dense retrieval & \gmind 34.5 & \gmind \textcolor{black!55}{54.5} & \gmind 60.0 & \gmind \textcolor{black!55}{65.1} & \gmind 48.8 & \gmind \textcolor{black!55}{50.7} \\
\rowcolor{gmrowcolor}\gmours & \gmind 55.1\gmsup{+20.6*} &  & \gmind 63.0\gmsup{+3.0} &  & \gmind 50.0\gmsup{+1.2} & \\
WorldMM & \gmind 49.2 & \gmind \textcolor{black!55}{65.0} & \gmind 60.0 & \gmind \textcolor{black!55}{66.0} & \gmind 44.7 & \gmind \textcolor{black!55}{60.0} \\
\rowcolor{gmrowcolor}\gmours & \gmind 57.1\gmsup{+7.8*} &  & \gmind 67.4\gmsup{+7.5*} &  & \gmind 52.8\gmsup{+8.2*} & \\
MERIT & \gmind 56.4 & \gmind \textcolor{black!55}{66.3} & \gmind 70.5 & \gmind \textcolor{black!55}{73.5} & \gmind 56.6 & \gmind \textcolor{black!55}{59.1} \\
\rowcolor{gmrowcolor}\gmours & \gmind 63.0\gmsup{+6.6*} &  & \gmind 71.4\gmsup{+0.9} &  & \gmind 58.5\gmsup{+2.0} & \\
\bottomrule
\end{tabular}}
\end{table}

%% file: sections/table_ablation.tex
\begin{table}[t]
\centering\footnotesize
\setlength{\tabcolsep}{0pt}
\renewcommand{\arraystretch}{1.1}
\caption{\textbf{Object-evidence card ablation.}
MERIT on 723 SuperMemory-VQA questions.
The first row reports accuracy (\%), and the other rows report the change in percentage points relative to MERIT alone. The control is a separate input, and each card row adds one component to the row above.}
\label{tab:ablation}
\scalebox{0.95}{%
\begin{tabular}[t]{@{}
  p{0.515\columnwidth}
  w{r}{0.110\columnwidth}
  w{r}{0.100\columnwidth}
  w{r}{0.165\columnwidth}
  w{r}{0.110\columnwidth}
@{}}
\toprule
\textbf{Answering input} &
\gmind \textbf{Detail} &
\gmind \textbf{Time} &
\gmind \textbf{Location} &
\gmind \textbf{All} \\
\midrule
MERIT alone
  & \gmind 55.0
  & \gmind 57.7
  & \gmind 55.6
  & \gmind 56.4 \\
\midrule
Extra scene evidence (control)
  & \gmind $-$3.6
  & \gmind $-$0.9
  & \gmind $-$4.5
  & \gmind $-$2.6 \\
\addlinespace[2pt]
Card: scene context
  & \gmind $-$1.3
  & \gmind +1.0
  & \gmind $-$3.0
  & \gmind $-$0.8 \\
\hspace{0.9em}+\,object descriptions
  & \gmind +13.6
  & \gmind +4.4
  & \gmind +0.4
  & \gmind +5.0 \\
\rowcolor{gmrowcolor}
\hspace{0.9em}+\,visual evidence (full card)
  & \gmind \textbf{+11.9}
  & \gmind \textbf{+5.2}
  & \gmind \textbf{+5.1}
  & \gmind \textbf{+6.6} \\
\bottomrule
\end{tabular}}
\end{table}

%% file: figures/selection.tex
\begin{figure}[t]
\centering
\includegraphics[width=\columnwidth]{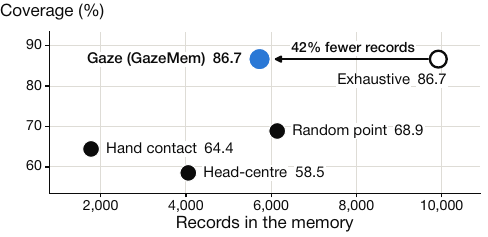}
\caption{\textbf{Object selection rules.} Coverage is the percentage of the objects mentioned in the questions that have a record in the memory.}
\label{fig:selection}
\end{figure}

%% file: figures/gaze_only.tex
\begin{figure}[t]
\centering
\includegraphics[width=\columnwidth]{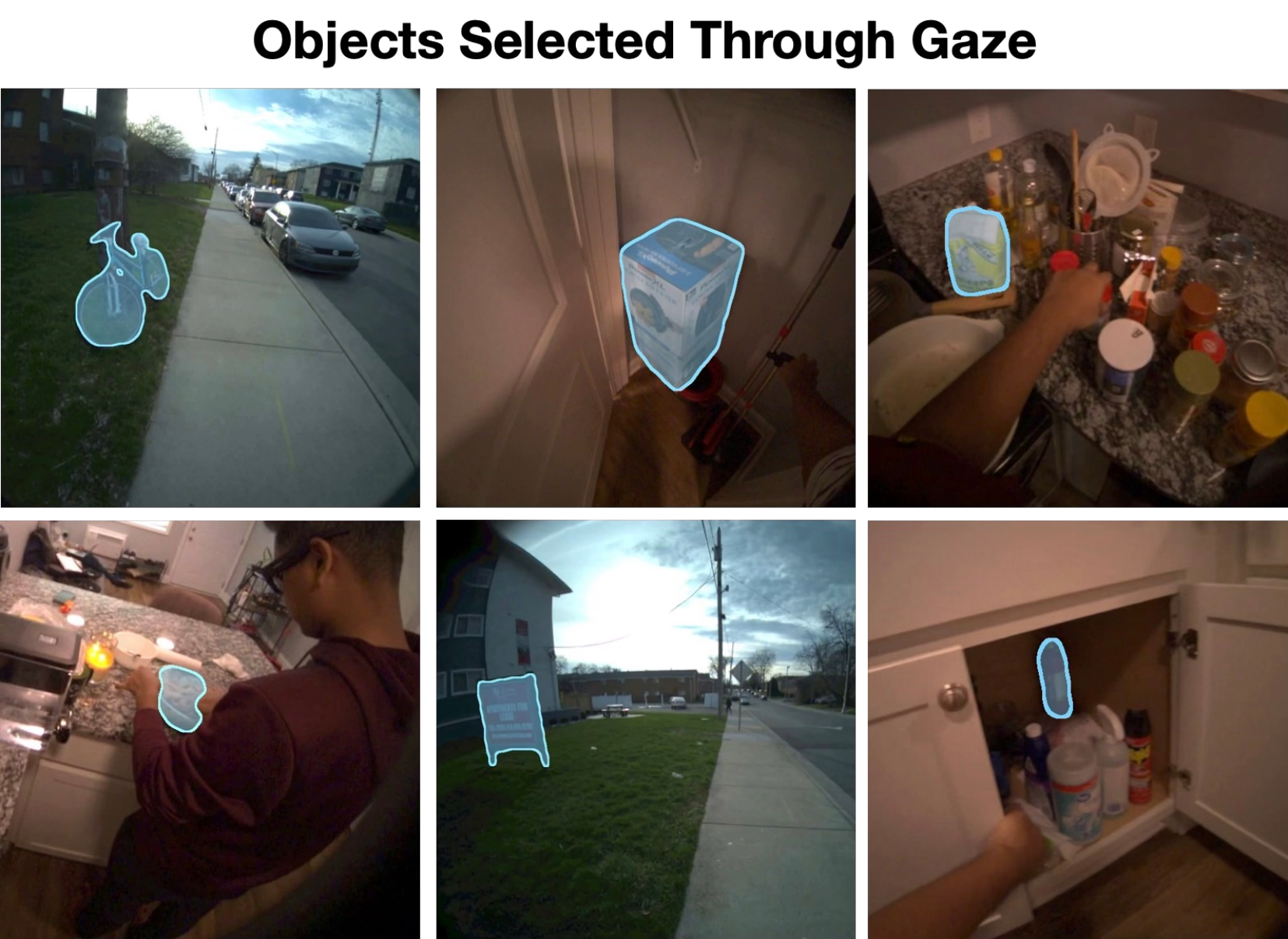}
\caption{\textbf{Gaze selection beyond hand interactions.} Blue overlays mark selected objects encountered outdoors, observed in household storage, or attended to during food preparation.}
\label{fig:gazeonly}
\end{figure}

%% file: sections/05_conclusion.tex
\section{Conclusion}
\label{sec:conclusion}
\ours{} introduces gaze-guided object memory to complement scene-based long egocentric video QA. By selecting objects through gaze and tracking them beyond moments of attention, it preserves detailed observations that scene descriptions may omit. These object memories improve question answering across two benchmarks and three existing QA systems. In a controlled selection study, gaze matches exhaustive selection in coverage of queried objects while producing 42\% fewer records.

%% file: sections/06_supplement.tex
\providecommand{\gmours}{\hspace{0.9em}+\,\ours{}}%
\providecolor{gmgainblue}{RGB}{23,74,133}

\noindent This supplementary material provides additional experimental details (Section~\ref{app:setup}), implementation details (Section~\ref{app:method}) and additional experimental results (Section~\ref{app:results}). The results extend the analysis of the gains, the ablation studies and the study of gaze selection in the main paper, and they examine how gaze dwell time can reduce a memory. Section~\ref{app:limitations} provides a discussion, Section~\ref{app:qualitative} presents qualitative examples and Section~\ref{app:prompts} lists the prompts.

\providecolor{gmgainblue}{RGB}{23,74,133}%
\providecommand{\gmgrp}[1]{\textit{#1}}%
\providecommand{\gmours}{\hspace{0.9em}+\,\ours{}}%
\providecommand{\gmind}{\hspace{0.55em}}%
\providecommand{\gmsup}[1]{\raisebox{0.62ex}{\fontsize{5.8}{6}\selectfont\textcolor{gmgainblue}{\,#1}}}%
\providecommand{\gmours}{\hspace{0.9em}+\,\ours{}}
\providecommand{\gmind}{\hspace{0.55em}}%
\providecommand{\gmyes}{\tikz[baseline=-0.1ex]\draw[line width=0.6pt,line cap=round,line join=round] (0,0.09)--(0.065,0.01)--(0.2,0.22);}
\providecommand{\gmno}{$\times$}
\providecommand{\gmsup}[1]{\raisebox{0.62ex}{\fontsize{5.8}{6}\selectfont\textcolor{gmgainblue}{\,#1}}}
\providecommand{\gmgrp}[1]{\textit{#1}}
\providecommand{\gmqualtt}{\def\_{\makebox[0.6em]{\rule[-1.1pt]{0.5em}{0.45pt}}}\ttfamily\fontsize{6.9}{8.3}\selectfont\hyphenpenalty=10000\exhyphenpenalty=10000\everypar{\hangindent=1.2em\hangafter=1}}
\providecommand{\gmqualcheck}{\tikz[baseline=-0.1ex]\draw[line width=0.7pt,line cap=round,line join=round] (0,0.09)--(0.065,0.01)--(0.2,0.22);}%
\providecommand{\gmquallab}[1]{{\rmfamily\footnotesize #1}\par\vspace{1pt}}
\setlength{\intextsep}{8pt plus 2pt minus 2pt}\setlength{\textfloatsep}{13pt plus 2pt minus 3pt}
\section{Additional experimental details}
\label{app:setup}

\paragraph{Benchmarks.}
SuperMemory-VQA~\citep{supermemoryvqa2026} comprises 4{,}853 multiple-choice questions about the recordings of ten wearers. The questions were drafted from the captions and speech transcripts of the recordings, without the gaze signal. We evaluate on the wearer with the most questions, who accounts for 1{,}023 questions in 20 recording sessions on five days. The benchmark also contains unanswerable questions, for which the correct option states that the question cannot be answered. They make up 228 of the 1{,}023 questions. One session has no video and another has no gaze recording, and the object memory therefore covers 18 sessions with 10.6 hours of video. All systems are nevertheless evaluated on the questions of all 20 sessions. EgoLifeQA~\citep{egolife2025} covers one week in the shared life of six wearers. Following prior work~\citep{worldmm2025,geb2026}, we evaluate on the 500 questions of one wearer. The recording of this wearer spans about 52 hours. The released captions are derived from human narration and the speech transcripts. The automatic captions are generated by GPT-5-mini for each 30-second clip from the frames and the speech transcript with speaker names, with the captioning prompt of WorldMM (Figure~\ref{fig:prompt_caption}).

\paragraph{Hosts.}
We run MERIT~\citep{merit2026} and WorldMM~\citep{worldmm2025} with their released code. Dense retrieval embeds the scene captions with Qwen3-Embedding-4B~\citep{qwen3embedding2025} and retrieves only captions that end before the question time.

\paragraph{Baselines.}
The Frames only baseline uniformly samples up to 256 frames from the recording before the question time. EgoRAG~\citep{egolife2025}, HippoRAG~2~\citep{hipporag2_2025} and LightRAG~\citep{lightrag2024} are run with their released code and with Qwen3.5-35B-A3B as their language model. HippoRAG~2 and LightRAG embed text with Qwen3-Embedding-4B. LightRAG retrieves in its hybrid mode with up to 40 entities, 40 relations and 20 passages, and its prompts contain about 7{,}300 tokens on average. Video-RAG~\citep{videorag2025} is run with its released code. Following the benchmark paper~\citep{supermemoryvqa2026}, it searches each session in segments of 30 minutes and passes up to 32 frames of the most relevant segment to the answering model. We omit its object-detection step, which was triggered for at most six of the 1{,}023 questions in preliminary runs and therefore hardly changes the prompts. Our run achieves 46.7\% on the evaluated wearer, which is consistent with the 45.5\% that the benchmark paper reports for Video-RAG over all ten wearers. Table~\ref{tab:eval_baseline_protocol} compares the answering input of the baselines and the hosts.

\begin{table}[!ht]
\centering\footnotesize
\setlength{\tabcolsep}{3pt}\renewcommand{\arraystretch}{1.1}
\caption{\textbf{Answering input of the baselines and the hosts.} Ranges cover the evaluation settings, frames are means per request, and answer tokens exclude the allowance for thinking.}
\label{tab:eval_baseline_protocol}
\resizebox{\linewidth}{!}{%
\begin{tabular}{@{}lccccc@{}}
\toprule
 & \textbf{\shortstack{Video\\frames}} & \textbf{\shortstack{Caption\\evidence}} & \textbf{\shortstack{Prompt\\tokens (k)}} & \textbf{\shortstack{Retrieval\\rounds}} & \textbf{\shortstack{Answer\\tokens}} \\
\midrule
Question only & none & none & 0.3--0.4 & none & 2{,}048 \\
Frames only & 256 & none & 68.6--69.6 & none & 2{,}048 \\
EgoRAG & none & $\le$3 sentences & 0.7--0.9 & 1 & 2{,}200 \\
HippoRAG~2 & none & 5 passages & 1.2--1.4 & 1 & 2{,}048 \\
Video-RAG & 31 & speech, on-screen text & 8.9--9.5 & 1 & 64 \\
\midrule
Dense retrieval & none & 10 captions & 2.0--2.5 & 1 & 2{,}048 \\
WorldMM & varies & captions, triples & 8--17 & agentic & 3{,}000 \\
MERIT & 82--95 & 21--30 captions & 44--51 & up to 5 & 4{,}000 \\
\bottomrule
\end{tabular}}
\end{table}

\paragraph{Models and decoding.}
All hosts and baselines answer with Qwen3.5-35B-A3B~\citep{qwen35_2026}, with thinking enabled and its default sampling settings (a temperature of 1.0, a top-$p$ of 0.95 and a top-$k$ of 20). The released configuration of MERIT uses greedy decoding for Qwen models, but we apply the default settings to every system. Within \ours{}, Qwen3.5-35B-A3B also writes the object records and verifies the retrieved records. It writes the records with greedy decoding and without thinking, and it verifies the records with thinking. Claude Opus extracts the object queries. It was accessed in October 2026 under the model alias \texttt{opus} and without tools. GPT-5-mini generates the automatic captions and the retrieval keys of MERIT, and \ours{} computes its text embeddings with Qwen3-Embedding-4B.

\paragraph{Answers and statistical tests.}
For each question, a host performs its retrieval once, and the answering model then answers the resulting request twice. With \ours{}, the object-evidence card is appended to the same request, and the retrieved evidence is therefore identical when a host is evaluated alone and with \ours{}. Following previous work~\citep{magicvideo2026,geb2026}, we test the significance of a gain with a bootstrap over the questions and consider the gain significant if its 95\% confidence interval excludes zero. Because a host is evaluated alone and with \ours{} on the same questions, our bootstrap is paired (20{,}000 resamples). Unless stated otherwise, the analyses of this supplement use the same test, and a star in a table marks a significant difference. Gains are computed from unrounded accuracies, and a reported gain can therefore differ by 0.1 from the difference of the rounded accuracies. For WorldMM, we exclude one SuperMemory-VQA question for which a run failed.

\paragraph{Evidence hit rate.}
Following MERIT~\citep{merit2026}, the evidence hit rate counts a question as a hit when retrieved evidence lies within 60 seconds of its annotated evidence. On EgoLifeQA, we compute it with the released evaluation script of MERIT, and on SuperMemory-VQA we apply the same criterion to the 795 questions with annotated evidence. For a host with \ours{}, the retrieved evidence also includes the timeline entries and the images of the card, but not its attention index (Section~\ref{app:method}). Table~\ref{tab:hit_full} also lists the hit rates that GEB reports, for reference only. GEB follows a criterion of its own, which counts a hit when the annotated evidence overlaps a caption or an object observation provided to its answering model.

\paragraph{Memories of the selection study.}
The five memories compared in the main paper (gaze, hand contact, head-centre, random point and exhaustive) are built from the same 418 clips of 30 seconds each. These control clips contain the annotated evidence of the 250 randomly sampled questions that the coverage audit uses. The head-centre memory selects the object at the centre of the camera image, and the random-point memory selects the object at a random image point. Both make as many selections in every clip as the gaze memory, which amounts to 13{,}241 selections in the control clips. The hand-contact memory selects one object for every grasp reported by a hand--object detector~\citep{shan2020hands}. Following GEB~\citep{geb2026}, the exhaustive memory keeps every segmented object that persists for two seconds or longer.

\paragraph{Coverage audit.}
The coverage audit measures how often a memory holds a record of the object that a question asks about. It uses a random sample of 250 questions that have an object query. For each question, an LLM judge (Claude Opus) examines one object that the question mentions (Figure~\ref{fig:prompt_coverage}). The judge first decides whether the object is visible in four frames of the annotated interval. We compute the coverage over the 135 objects that the judge finds visible. For each of these objects, the judge then decides which records of the five memories show it. It sees the records as images in random order and without their source. A memory covers the object if the judge accepts one of its records with a stored view within 15 seconds of the annotated interval. Each decision counts only if two independent runs of the judge agree on it.

\paragraph{Reliability of the audit.}
To assess the reliability of the LLM judge, two authors independently labelled candidate records of the five memories for 40 randomly drawn questions of the audit. For each question, they marked which candidates show the mentioned object. The labelling interface hid from the authors which memory a candidate came from and how the judge had rated it. A candidate counts as accepted only if both authors accept it. From these labels, each memory is judged to cover the object or not, which gives 200 coverage decisions (40 questions for each of the five memories). The authors agree with the judge in 180 of them (Cohen's $\kappa=0.80$).

\section{Additional implementation details}
\label{app:method}

\paragraph{Memory construction.}
Table~\ref{tab:settings} lists the settings of object selection, tracking and record writing. The eye tracker and the scene camera are a few centimetres apart, and the position of a gaze sample in the image therefore depends on the depth of the gazed point. We estimate the depth of each frame~\citep{depthpro2024} and project every gaze sample into the image using the device calibration. Each gaze sample is assigned to the frame nearest in time. A sample inside an object region has weight 1. To tolerate small errors of the projected gaze point, a gaze sample within $2^\circ$ of an object region still counts for this region, with a weight that decreases linearly to zero at $2^\circ$. The dwell time on an object is the sum of the sample weights divided by the gaze rate.

\begin{table}[!t]
\centering\footnotesize
\setlength{\tabcolsep}{4pt}\renewcommand{\arraystretch}{1.12}
\caption{\textbf{Main settings of the memory construction.}}
\label{tab:settings}
\begin{tabular}{@{}p{0.25\columnwidth}>{\raggedright\arraybackslash}p{0.70\columnwidth}@{}}
\toprule
\textbf{Step} & \textbf{Setting} \\
\midrule
Frames and gaze & frames at 4\,Hz; gaze at 60\,Hz on SuperMemory-VQA and at 10\,Hz on EgoLifeQA \\
Gaze projection & depth from Depth Pro~\citep{depthpro2024} and the calibration of the device model \\
Segmentation & SAM~3~\citep{sam3carion2026} with the prompts ``object'', ``item'' and ``thing'' \\
Gaze on a region & regions linked across frames by optical flow~\citep{farneback2003}; full weight inside a region, falling linearly to zero at $2^\circ$ outside \\
Selection & dwell time of at least 50\,ms \\
Point prompt & stable gaze (samples within $2^\circ$ of their median) that no region covers \\
Tracker & SAM~2.1~\citep{sam2ravi2024}, at most 60\,s backward and 120\,s forward \\
Identity check & DINOv3~\citep{dinov3_2025} every 0.5\,s; a track ends after three consecutive failed checks or after 20\,s out of view \\
Record views & up to four identity views and up to five state views \\
\bottomrule
\end{tabular}
\end{table}

\paragraph{Question parser.}
The question parser receives only the text of the question, without the answer options and the question time. In addition to the phrase $a_u$ and the requested information $p_u$, it assigns each mentioned object one of 13 request types, which are defined in its prompt (Figure~\ref{fig:prompt_parser}). Ten of these types request observations of an object and form the three groups used in the ablation of the main paper. The remaining three types are a spoken fact, a task or reminder and an unresolved reference, and they do not yield an object query.

\paragraph{Ranking.}
The ranking combines two criteria, the match of a record with the queried object ($m_a$) and its match with the requested information ($m_g$). The similarity scores of the two criteria are not on a common scale. We therefore fuse their rankings by reciprocal rank with the constant $\kappa=60$ of the original method~\citep{cormack2009rrf}. The first criterion receives the larger weight ($\lambda=0.6$), because a record of a different object is not useful regardless of how well its fields match the request. Table~\ref{tab:field_weights} lists the field weights $w_g$ for the ten request types. Some questions ask about the latest observation of an object, for example where it was last seen. They need the most recent record of the object, which is not necessarily the record that matches the query best. For these questions, a recency step therefore reorders the first 40 records. It moves the records that match the queried object well ($m_a\geq0.45$) to the front. Among them, the records in which the object is moved or put down come first, since such a record can show where the object was left. Within each group, the records are sorted from the most recent view to the earliest. The verification step then receives the first $K=20$ records of the resulting order.

\begin{table}[!ht]
\centering\footnotesize
\setlength{\tabcolsep}{4pt}\renewcommand{\arraystretch}{1.1}
\caption{\textbf{Field weights of the second ranking criterion} for the ten request types. A dash means that a field group is not ranked for the request type.}
\label{tab:field_weights}
\begin{tabular}{@{}llcccc@{}}
\toprule
 & \textbf{Request type} & \textbf{\shortstack{Appear-\\ance}} & \textbf{\shortstack{Printed\\text}} & \textbf{\shortstack{Loca-\\tion}} & \textbf{State} \\
\midrule
Detail & printed text & 0.2 & 0.8 & -- & -- \\
 & appearance & 0.8 & 0.2 & -- & -- \\
\midrule
Location & observed location & -- & -- & 0.8 & -- \\
 & latest location & -- & -- & 0.5 & -- \\
 & placement & -- & -- & 0.3 & -- \\
\midrule
Time & episode with the object & 0.3 & -- & 0.3 & -- \\
 & details of an episode & 0.25 & 0.25 & -- & -- \\
 & order of events & -- & -- & 0.15 & -- \\
 & number of events & -- & 0.2 & -- & -- \\
 & change of state & -- & -- & -- & 0.5 \\
\bottomrule
\end{tabular}
\end{table}

\paragraph{Verification.}
The verification request contains the description of each candidate record, a close-up of the object and the full frame from which the close-up was cropped. It also contains the question without its answer options. For each candidate, the model makes two judgements. It first judges whether the candidate shows the queried object, and only the candidates that do are accepted. It then judges whether the view of the candidate helps to answer the question. The card shows close-ups only of the accepted records with a helpful view.

\paragraph{Timeline of the card.}
The timeline (Figure~\ref{fig:prompt_card}) lists observations of the queried objects. It covers the day on which the question is asked, and all earlier days as well if the question refers to an earlier episode. The timeline holds at most 18 entries. They are divided among the queried objects, and every object has room for at least three entries. If an object has more observations than its share, the card keeps the two most recent accepted observations and selects the others by their relevance to the question. The relevance of an observation is the sum of three standardized scores of its clip. The first is the highest similarity between the question and the retrieval keys of the scene caption, which we extract with the released code of MERIT~\citep{merit2026}. The second is the similarity between the question and a description of what happens to the gazed objects in the clip. Qwen3.5-35B-A3B writes this description from the scene caption and up to three frames. The third is the time of the clip, which favours recent observations. The keys and the descriptions are computed once per clip and are the same for every host. Besides the accepted records, the timeline can list candidates that were not accepted, marked as unverified.

\paragraph{Images and further content of the card.}
A card includes up to two close-ups of accepted records with a helpful view and up to two full frames showing the last view of a queried object. For a location question, it also includes the frames three seconds before and after this view, which show the surroundings of the object. The card ends with an attention index in text form, which lists the 20 other objects that the wearer looked at most often on the day of the question, together with the times and places of their observations. It serves as a time index of the wearer's other activities during that day.

\paragraph{Size of the memory and question-time cost.}
The object memory of SuperMemory-VQA contains 13{,}795 records for 10.6 hours of video, and that of EgoLifeQA contains 85{,}617 records for 52 hours. On the 418 control clips of the selection study (Section~\ref{app:setup}), the gaze memory requires 39\% fewer tracked object frames and 42\% fewer prompt tokens for writing the records than the exhaustive memory. At question time, \ours{} requires one call of the question parser and one verification request per object query. The card adds between 4{,}900 and 6{,}300 prompt tokens to the answering request of a host, which is about 10\% of the answering request of MERIT.

\section{Additional experimental results}
\label{app:results}

\subsection{Analysis of the gains}
\label{app:gains}

\paragraph{Gain by answer availability.}
\ours{} builds on the premise that scene captions lack the details of individual objects. To examine this premise, we analyse whether the text retrieved by a host already contains the answer to a question. We approximate this by the answer words of a question, which are the words that appear in the correct option but in none of the other options after stop-word removal and stemming. A text contains the answer if it includes all answer words. For the question in Figure~\ref{fig:qual-detail}, for example, the only answer word is the number 100. Among the 454 answerable questions with a card that have answer words, the retrieved text contains the answer for fewer than half (Table~\ref{tab:answer-words}). The gain of \ours{} is most pronounced when the card contains the answer and the retrieved text does not, where the accuracy of dense retrieval rises from 6.7\% to 64.2\%. This result indicates that the object records provide the details that the retrieved captions lack.

\providecommand{\gmyes}{\tikz[baseline=-0.1ex]\draw[line width=0.6pt,line cap=round,line join=round] (0,0.09)--(0.065,0.01)--(0.2,0.22);}
\providecommand{\gmno}{$\times$}
\providecolor{gmgainblue}{RGB}{23,74,133}
\providecommand{\gmsup}[1]{\raisebox{0.62ex}{\fontsize{5.8}{6}\selectfont\textcolor{gmgainblue}{\,#1}}}
\begin{table}[!ht]
\centering\footnotesize
\setlength{\tabcolsep}{2.8pt}\renewcommand{\arraystretch}{1.1}
\caption{\textbf{Gain by answer availability.} Accuracy (\%) on the 454 answerable SuperMemory-VQA questions with a card that have answer words. A check mark indicates that the retrieved text or the card contains all answer words. Superscripts give the gain, and $^{*}$ marks a significant one.}
\label{tab:answer-words}
\begin{tabular}{@{}ccrllrll@{}}
\toprule
\multicolumn{2}{@{}c}{\textbf{Answer in}} & \multicolumn{3}{c}{\textbf{Dense retrieval}} & \multicolumn{3}{c@{}}{\textbf{MERIT}} \\
\cmidrule(r){1-2}\cmidrule(lr){3-5}\cmidrule(l){6-8}
\shortstack{retrieved\\text} & card & $n$ & Alone & +\,\ours{} & $n$ & Alone & +\,\ours{} \\
\midrule
\gmno & \gmyes & 127 & 6.7 & 64.2\gmsup{+57.5*} & 83 & 44.0 & 72.3\gmsup{+28.3*} \\
\gmyes & \gmyes & 84 & 32.7 & 53.0\gmsup{+20.2*} & 128 & 55.5 & 65.2\gmsup{+9.8*} \\
\gmyes & \gmno & 44 & 33.0 & 52.3\gmsup{+19.3*} & 87 & 52.3 & 57.5\gmsup{+5.2} \\
\gmno & \gmno & 199 & 19.3 & 38.4\gmsup{+19.1*} & 156 & 45.8 & 47.8\gmsup{+1.9} \\
\bottomrule
\end{tabular}
\end{table}
\paragraph{Gain by the records on the card.}
The card should help most when it contains a record of the queried object from the moment that the question asks about. To test this, we divide the answerable questions with annotated evidence and a card into three groups according to the accepted records on their card (Table~\ref{tab:evidence}). In the first group, the card contains an accepted record of the queried object at the annotated evidence (within 60 seconds of it). In the second group, the accepted records of the object come only from other times. In the third group, the card contains no accepted record. The first group comprises 54\% of the questions, and the hosts gain 11.7 to 37.5 points on it. The gain is smaller in the second group, where it remains significant for every host. A record from another time can still provide the details of the object that do not change, such as its printed text. In the third group, only dense retrieval still gains significantly. The gain of \ours{} is thus largest when the card provides a record of the queried object from the moment that the question asks about.

\providecommand{\gmours}{\hspace{0.9em}+\,\ours{}}
\providecommand{\gmind}{\hspace{0.55em}}%
\begin{table}[!ht]
\centering\footnotesize
\setlength{\tabcolsep}{0pt}\renewcommand{\arraystretch}{1.1}
\caption{\textbf{Gain by the records on the card.} Accuracy (\%) on the 568 answerable SuperMemory-VQA questions with annotated evidence and a card, grouped by the accepted records of the queried object on the card. A superscript gives the gain over the same host alone, with an asterisk when it is significant.}
\label{tab:evidence}
\begin{tabular}[t]{@{}p{0.270\columnwidth}w{l}{0.235\columnwidth}w{l}{0.265\columnwidth}w{l}{0.230\columnwidth}@{}}
\toprule
 & \gmind \shortstack[l]{\textbf{Record at}\\\textbf{the evidence}} & \gmind \shortstack[l]{\textbf{Record from}\\\textbf{another time}} & \gmind \shortstack[l]{\textbf{No accepted}\\\textbf{record}} \\
Questions & \gmind 309 (54\%) & \gmind 181 (32\%) & \gmind 78 (14\%) \\
\midrule
Dense retrieval & \gmind 23.0 & \gmind 20.2 & \gmind 16.7 \\
\rowcolor{gmrowcolor}\gmours & \gmind 60.5\gmsup{+37.5*} & \gmind 44.5\gmsup{+24.3*} & \gmind 23.1\gmsup{+6.4*} \\
WorldMM & \gmind 47.6 & \gmind 43.1 & \gmind 30.1 \\
\rowcolor{gmrowcolor}\gmours & \gmind 62.8\gmsup{+15.3*} & \gmind 51.1\gmsup{+8.0*} & \gmind 30.1\gmsup{+0.0} \\
MERIT & \gmind 54.5 & \gmind 50.3 & \gmind 37.8 \\
\rowcolor{gmrowcolor}\gmours & \gmind 66.2\gmsup{+11.7*} & \gmind 58.0\gmsup{+7.7*} & \gmind 39.1\gmsup{+1.3} \\
\bottomrule
\end{tabular}
\end{table}

\paragraph{Robustness of the hit rate.}
Table~\ref{tab:hit_full} extends the evidence hit rates of the main paper with two caption-based baselines and with the hit rates that MERIT and GEB report on EgoLifeQA. The hit rates of the main paper allow a tolerance of 60 seconds around the annotated evidence. We also compute the hit rate without this tolerance, which requires the retrieved evidence to overlap the annotated evidence itself. Under this stricter criterion, \ours{} still improves the hit rate of every host by 9 to 20 points. The card thus reaches the annotated evidence itself and not only the time around it.

\paragraph{Amount of added evidence.}
To isolate the benefit of the card from simply providing additional evidence, we compare it against a scene-clip control. This control replaces the card with an equal number of scene clips selected immediately below the host's retrieved clips in the retrieval ranking. Across all hosts and both benchmarks, the card reaches the annotated evidence more frequently than the control (Table~\ref{tab:hit_full}), suggesting that its advantage comes from more targeted evidence rather than a larger amount of evidence. Section~\ref{app:ablations} further evaluates the impact of a scene control on end-to-end accuracy.

\begin{table}[!ht]
\centering\footnotesize
\setlength{\tabcolsep}{0pt}\renewcommand{\arraystretch}{1.1}
\caption{\textbf{Evidence hit rate} (\%), with a tolerance of 60 seconds around the annotated evidence and without it. $^{\dagger}$~Reported by MERIT~\citep{merit2026} under its own protocol. $^{\S}$~Reported by GEB under a criterion of its own, for reference. A superscript gives the gain over the host alone, and every gain is significant. In the rows with scene clips, the card is replaced by as many next-ranked scene clips as it adds new clips, ranked by the search queries of MERIT on SuperMemory-VQA and by dense retrieval on EgoLifeQA. With \ours{}, the hit rate is significantly higher than with these scene clips except for MERIT with released captions. Bold marks the highest hit rate in each column of a host block.}
\label{tab:hit_full}
\begin{tabular}[t]{@{}p{0.340\columnwidth}w{l}{0.240\columnwidth}w{l}{0.210\columnwidth}w{l}{0.210\columnwidth}@{}}
\toprule
 & \gmind \shortstack[l]{\textbf{SuperMemory-}\\\textbf{VQA}} & \gmind \shortstack[l]{\textbf{EgoLifeQA}\\\textbf{released}} & \gmind \shortstack[l]{\textbf{EgoLifeQA}\\\textbf{automatic}} \\
\midrule
\multicolumn{4}{@{}l}{\gmgrp{Retrieval and memory systems}} \\
EgoRAG~\citep{egolife2025}$^{\dagger}$ & \gmind -- & \gmind 15 & \gmind -- \\
EgoRAG~\citep{egolife2025} & \gmind -- & \gmind 22.6 & \gmind 15.4 \\
MAGIC-Video~\citep{magicvideo2026}$^{\S}$ & \gmind -- & \gmind 37.6 & \gmind -- \\
HippoRAG~2~\citep{hipporag2_2025} & \gmind -- & \gmind 42.6 & \gmind 32.6 \\
WorldMM~\citep{worldmm2025}$^{\dagger}$ & \gmind -- & \gmind 53 & \gmind -- \\
MERIT~\citep{merit2026}$^{\dagger}$ & \gmind -- & \gmind 56 & \gmind -- \\
GEB~\citep{geb2026}$^{\S}$ & \gmind -- & \gmind 58.9 & \gmind -- \\
\midrule
\multicolumn{4}{@{}l}{\gmgrp{Hosts, tolerance of 60 seconds (main paper)}} \\
Dense retrieval & \gmind 58.5 & \gmind 51.8 & \gmind 46.0 \\
\hspace{0.9em}+\,scene clips (control) & \gmind 71.1\gmsup{+12.6} & \gmind 60.6\gmsup{+8.8} & \gmind 53.4\gmsup{+7.4} \\
\rowcolor{gmrowcolor}\gmours & \gmind 76.6\gmsup{+18.1} & \gmind 65.4\gmsup{+13.6} & \gmind 59.4\gmsup{+13.4} \\
WorldMM & \gmind 64.5 & \gmind 61.8 & \gmind 59.2 \\
\hspace{0.9em}+\,scene clips (control) & \gmind 76.1\gmsup{+11.6} & \gmind 69.0\gmsup{+7.2} & \gmind 65.4\gmsup{+6.2} \\
\rowcolor{gmrowcolor}\gmours & \gmind 80.4\gmsup{+15.9} & \gmind \textbf{72.2}\gmsup{+10.4} & \gmind \textbf{70.2}\gmsup{+11.0} \\
MERIT & \gmind 78.9 & \gmind 59.4 & \gmind 53.6 \\
\hspace{0.9em}+\,scene clips (control) & \gmind 80.9\gmsup{+2.0} & \gmind 67.4\gmsup{+8.0} & \gmind 60.2\gmsup{+6.6} \\
\rowcolor{gmrowcolor}\gmours & \gmind \textbf{85.4}\gmsup{+6.5} & \gmind 68.8\gmsup{+9.4} & \gmind 64.6\gmsup{+11.0} \\
\midrule
\multicolumn{4}{@{}l}{\gmgrp{Hosts, no tolerance}} \\
Dense retrieval & \gmind 46.2 & \gmind 38.2 & \gmind 31.8 \\
\hspace{0.9em}+\,scene clips (control) & \gmind 59.4\gmsup{+13.2} & \gmind 46.4\gmsup{+8.2} & \gmind 37.4\gmsup{+5.6} \\
\rowcolor{gmrowcolor}\gmours & \gmind 66.5\gmsup{+20.4} & \gmind 52.0\gmsup{+13.8} & \gmind 45.6\gmsup{+13.8} \\
WorldMM & \gmind 61.6 & \gmind 57.0 & \gmind 53.8 \\
\hspace{0.9em}+\,scene clips (control) & \gmind 71.3\gmsup{+9.7} & \gmind 62.8\gmsup{+5.8} & \gmind 57.8\gmsup{+4.0} \\
\rowcolor{gmrowcolor}\gmours & \gmind 76.7\gmsup{+15.1} & \gmind \textbf{66.8}\gmsup{+9.8} & \gmind \textbf{62.8}\gmsup{+9.0} \\
MERIT & \gmind 68.4 & \gmind 44.2 & \gmind 37.0 \\
\hspace{0.9em}+\,scene clips (control) & \gmind 72.1\gmsup{+3.6} & \gmind 51.6\gmsup{+7.4} & \gmind 43.4\gmsup{+6.4} \\
\rowcolor{gmrowcolor}\gmours & \gmind \textbf{78.0}\gmsup{+9.6} & \gmind 54.2\gmsup{+10.0} & \gmind 48.8\gmsup{+11.8} \\
\bottomrule
\end{tabular}
\end{table}

\paragraph{Results by question category on EgoLifeQA.}
Table~\ref{tab:eval_all_categories} extends the EgoLifeQA results of the main paper to the four remaining question categories. EntityLog is the category that concerns objects, and \ours{} improves the accuracy on this category for every host with both caption sources. The gains of WorldMM and MERIT are significant. No change is significant in the remaining categories (events, habits, relations and tasks). \ours{} thus raises the accuracy on the questions about objects, as it is designed to do.

\providecommand{\gmours}{\hspace{0.9em}+\,\ours{}}
\providecommand{\gmind}{\hspace{0.55em}}%
\providecommand{\gmgrp}[1]{\textit{#1}}
\begin{table}[!ht]
\centering\footnotesize
\setlength{\tabcolsep}{0pt}\renewcommand{\arraystretch}{1.1}
\caption{\textbf{All question categories of EgoLifeQA.} Accuracy (\%) on EntityLog (EL), EventRecall (ER), HabitInsight (HI), RelationMap (RM) and TaskMaster (TM). $^{*}$ marks a significant difference from the same host alone.}
\label{tab:eval_all_categories}
\begin{tabular}[t]{@{}p{0.28\columnwidth}*{6}{w{l}{0.12\columnwidth}}@{}}
\toprule
 & \gmind \textbf{EL} & \gmind \textbf{ER} & \gmind \textbf{HI} & \gmind \textbf{RM} & \gmind \textbf{TM} & \gmind \textbf{All} \\
\midrule
\multicolumn{7}{@{}l}{\gmgrp{Released captions}} \\
EgoRAG & \gmind 38.8 & \gmind 51.6 & \gmind 39.3 & \gmind 45.6 & \gmind 40.5 & \gmind 44.0 \\
HippoRAG~2 & \gmind 56.4 & \gmind 56.0 & \gmind 61.5 & \gmind 62.8 & \gmind 59.5 & \gmind 58.9 \\
Dense retrieval & \gmind 58.4 & \gmind 63.1 & \gmind 62.3 & \gmind 64.8 & \gmind 62.7 & \gmind 62.2 \\
\rowcolor{gmrowcolor}\gmours & \gmind 63.2 & \gmind 65.1 & \gmind 63.9 & \gmind 64.0 & \gmind 62.7 & \gmind 63.9 \\
WorldMM & \gmind 53.6 & \gmind 62.3 & \gmind 69.7 & \gmind 66.8 & \gmind 65.9 & \gmind 62.6 \\
\rowcolor{gmrowcolor}\gmours & \gmind 66.4$^{*}$ & \gmind 66.3 & \gmind 70.5 & \gmind 66.4 & \gmind 65.9 & \gmind 66.8$^{*}$ \\
MERIT & \gmind 64.8 & \gmind 73.8 & \gmind 71.3 & \gmind 72.0 & \gmind 81.7 & \gmind 71.8 \\
\rowcolor{gmrowcolor}\gmours & \gmind 71.6$^{*}$ & \gmind 71.0 & \gmind 70.5 & \gmind 70.8 & \gmind 81.0 & \gmind 72.3 \\
\midrule
\multicolumn{7}{@{}l}{\gmgrp{Automatic captions}} \\
EgoRAG & \gmind 35.6 & \gmind 42.1 & \gmind 39.3 & \gmind 33.2 & \gmind 38.9 & \gmind 37.5 \\
HippoRAG~2 & \gmind 48.4 & \gmind 46.4 & \gmind 59.8 & \gmind 39.6 & \gmind 52.4 & \gmind 47.6 \\
Dense retrieval & \gmind 52.4 & \gmind 53.6 & \gmind 46.7 & \gmind 44.4 & \gmind 49.2 & \gmind 49.6 \\
\rowcolor{gmrowcolor}\gmours & \gmind 55.6 & \gmind 54.4 & \gmind 45.1 & \gmind 44.0 & \gmind 49.2 & \gmind 50.3 \\
WorldMM & \gmind 40.0 & \gmind 52.0 & \gmind 58.2 & \gmind 54.4 & \gmind 60.3 & \gmind 51.4 \\
\rowcolor{gmrowcolor}\gmours & \gmind 56.4$^{*}$ & \gmind 54.4 & \gmind 57.4 & \gmind 54.0 & \gmind 61.1 & \gmind 56.0$^{*}$ \\
MERIT & \gmind 56.0 & \gmind 62.7 & \gmind 52.5 & \gmind 56.8 & \gmind 57.9 & \gmind 57.7 \\
\rowcolor{gmrowcolor}\gmours & \gmind 60.8$^{*}$ & \gmind 62.7 & \gmind 52.5 & \gmind 56.4 & \gmind 57.9 & \gmind 58.8 \\
\bottomrule
\end{tabular}
\end{table}

\subsection{Ablation studies}
\label{app:ablations}

\paragraph{Scene-evidence control.}
MERIT answers from the clips that rank highest for its search queries. In the scene-evidence control, we replace the card with the clips that rank directly below them, in a comparable amount of text and images. The added clips are relevant, as they raise the evidence hit rate of MERIT (Table~\ref{tab:scene-control}). The accuracy of MERIT nevertheless decreases with the control, whereas it increases with the card. On the 28 questions for which the control retrieves annotated evidence that MERIT alone misses, the accuracy does not rise (39.3\% alone and 37.5\% with the control). On the 52 questions for which the card provides this evidence, the accuracy rises significantly from 37.5\% to 50.0\%. This suggests that a scene caption of the relevant moment rarely states the object detail that a question asks for, whereas an object record provides this detail.

\begin{table}[!ht]
\centering\footnotesize
\setlength{\tabcolsep}{0pt}\renewcommand{\arraystretch}{1.1}
\caption{\textbf{Scene-evidence control for MERIT.} Evidence hit rate over the questions with annotated evidence and accuracy over the questions with a card (\%). \emph{Added items} is the mean number of clips, or of card entries and images, that are added per question with a card. The control matches the size of the card without the additional frames of location questions. Without these frames, the card reaches an accuracy of 61.5\%.}
\label{tab:scene-control}
\begin{tabular}{@{}p{0.49\columnwidth}w{c}{0.17\columnwidth}w{c}{0.17\columnwidth}w{c}{0.17\columnwidth}@{}}
\toprule
\textbf{Answering input} & \textbf{\shortstack{Added\\items}} & \textbf{Hit rate} & \textbf{Accuracy} \\
\midrule
MERIT alone & -- & 78.9 & 56.4 \\
\hspace{0.9em}+\,scene evidence (control) & 24.6 & 82.4 & 53.8 \\
\rowcolor{gmrowcolor}\hspace{0.9em}+\,card (\ours{}) & 22.4 & 85.4 & 63.0 \\
\bottomrule
\end{tabular}
\end{table}

\paragraph{Efficiency of the visual evidence.}
\label{app:frames}
Video frames are the costly part of the answering request of a host. On SuperMemory-VQA, for example, MERIT sends almost one hundred frames per question and WorldMM more than fifty. A card contains only a few images, which \ours{} selects for the queried object. Of these images, 40.0\% lie within 60 seconds of the annotated evidence, compared with 10.9\% of the video frames of MERIT. We therefore examine whether the few images of a card are more efficient visual evidence than the video frames of a host. We test this on MERIT, which sends the most frames. We remove them from its answering request or keep one frame of each retrieved clip, and we leave the rest of the request unchanged (Table~\ref{tab:frames}). Without the card, the accuracy of MERIT decreases by about ten points when its video frames are removed. With the card and without its video frames, MERIT reaches 59.9\%, which is significantly higher than the 56.4\% that it reaches with its video frames and without the card. \ours{} thus selects visual evidence more efficiently than the host. A card with fewer than four images on average leads to more accurate answers than the video frames of the host, at about one fifth of the prompt tokens.

\begin{table}[!ht]
\centering\footnotesize
\setlength{\tabcolsep}{0pt}\renewcommand{\arraystretch}{1.1}
\caption{\textbf{Efficiency of the visual evidence.} Accuracy (\%) of MERIT on the 723 SuperMemory-VQA questions with a card, with the mean number of images and of prompt tokens in the answering request. Table~\ref{tab:eval_baseline_protocol} gives these means over all questions. The first two rows come from the main evaluation and the others from a separate run with the same answering model and decoding settings.}
\label{tab:frames}
\begin{tabular}{@{}p{0.46\columnwidth}w{c}{0.16\columnwidth}w{c}{0.19\columnwidth}w{c}{0.19\columnwidth}@{}}
\toprule
\textbf{Answering input} & \textbf{Images} & \shortstack{\textbf{Prompt}\\\textbf{tokens (k)}} & \textbf{Accuracy} \\
\midrule
MERIT alone & \phantom{1}96.7 & 52.5 & 56.4 \\
\rowcolor{gmrowcolor}\hspace{0.9em}+\,card (\ours{}) & 100.4 & 58.0 & 63.0 \\
\midrule
MERIT with one frame per clip & \phantom{1}27.0 & 18.6 & 51.9 \\
\rowcolor{gmrowcolor}\hspace{0.9em}+\,card (\ours{}) & \phantom{1}30.7 & 24.2 & 61.8 \\
\midrule
MERIT without its video frames & \phantom{10}0\phantom{.0} & \phantom{5}5.5 & 46.5 \\
\rowcolor{gmrowcolor}\hspace{0.9em}+\,card (\ours{}) & \phantom{10}3.7 & 11.0 & 59.9 \\
\bottomrule
\end{tabular}
\end{table}

\paragraph{Detailed scene captions.}
If scene captions lack object details, an alternative to an object memory is to generate more detailed captions. We evaluate this alternative on SuperMemory-VQA with dense retrieval and MERIT. For this ablation, Qwen3.5-35B-A3B generates two sets of captions from the same frames, one with the standard prompt and one with a detailed prompt (Figure~\ref{fig:prompt_caption}). The detailed prompt requests as many details as possible, including the colours, shapes and textures of objects and the text visible in the frames. The average caption grows from 63 to 228 words. The detailed captions improve the accuracy on Visual Recall, but the overall accuracy remains nearly unchanged (Table~\ref{tab:detailed}). Adding the card to the detailed captions yields a further significant gain of 10.1 points for dense retrieval and 2.9 points for MERIT. Longer captions thus recover part of the object details, whereas the object records provide evidence beyond these captions.

\providecolor{gmgainblue}{RGB}{23,74,133}
\providecommand{\gmdb}[1]{{\fontsize{6.6}{7}\selectfont\textcolor{gmgainblue}{#1}}}
\providecommand{\gmd}[1]{{\fontsize{6.6}{7}\selectfont\textcolor{gmgaincolor}{#1}}}%
\providecommand{\gml}[1]{{\fontsize{6.6}{7}\selectfont\textcolor{black!50}{#1}}}%
\providecommand{\gmgrp}[1]{\textit{#1}}%
\providecommand{\gmours}{\hspace{0.8em}+\,\ours{}}%
\begin{table}[!ht]
\centering\footnotesize
\setlength{\tabcolsep}{0pt}\renewcommand{\arraystretch}{1.08}
\caption{\textbf{Detailed scene captions.} Accuracy (\%) on SuperMemory-VQA with captions written by Qwen3.5-35B-A3B. A superscript gives the gain over the detailed captions alone, with an asterisk when it is significant.}
\label{tab:detailed}
\begin{tabular}{@{}l*{3}{>{\hspace{12pt}}r>{\hspace{1.3pt}}l}@{}}
\toprule
\textbf{Scene captions} & \multicolumn{2}{>{\hspace{12pt}}l}{\textbf{All}} & \multicolumn{2}{>{\hspace{12pt}}l}{\shortstack[l]{\textbf{Visual}\\\textbf{Recall}}} & \multicolumn{2}{>{\hspace{12pt}}l}{\shortstack[l]{\textbf{Object}\\\textbf{Location}}} \\
\midrule
\multicolumn{7}{@{}l}{\gmgrp{Dense retrieval}} \\
Standard captions & 38.1 &  & 31.7 &  & 36.4 &  \\
Detailed captions & 39.1 &  & 44.9 &  & 36.7 &  \\
\rowcolor{gmrowcolor}\gmours & 49.2 & \gmsup{+10.1*} & 58.6 & \gmsup{+13.7*} & 52.4 & \gmsup{+15.8*} \\
\addlinespace[3pt]
\multicolumn{7}{@{}l}{\gmgrp{MERIT}} \\
Standard captions & 55.5 &  & 52.3 &  & 51.7 &  \\
Detailed captions & 55.0 &  & 58.9 &  & 51.2 &  \\
\rowcolor{gmrowcolor}\gmours & 58.0 & \gmsup{+2.9*} & 63.7 & \gmsup{+4.9*} & 52.7 & \gmsup{+1.5} \\
\bottomrule
\end{tabular}
\end{table}

\paragraph{Card ablation for all hosts.}
\label{app:card-parts}
We extend the card ablation of the main paper from MERIT to all three hosts (Table~\ref{tab:card-parts}). The scene context provides the times and scene captions of the moments retrieved by the object queries, without any object description. Over all questions with a card, it improves the accuracy of dense retrieval but not that of WorldMM and MERIT, whose gain therefore cannot be attributed to the retrieved moments alone. The object descriptions account for most of the gain of every host and are most effective on detail questions. The visual evidence is most effective on location questions, for which the card adds the frames that surround the last observation of the queried object.

\input{sections/table_supp_card_parts}

\paragraph{Card with accepted records only.}
\label{app:reduced-card}
In addition to the timelines of the accepted records, a card contains a note on how to read it, entries for candidates that the verification did not accept and the attention index. To measure the contribution of this additional content, we reduce every card of SuperMemory-VQA to the timelines of its accepted records with their scene captions and images (Table~\ref{tab:reduced-card}). With the reduced card, every host remains more accurate than alone and retains most of its gain. With the full card, the accuracy is 1.2 to 2.8 points higher. The gain of \ours{} thus stems mainly from the accepted records and their images, and the additional content adds a small further gain for every host.

\begin{table}[!ht]
\centering\footnotesize
\setlength{\tabcolsep}{0pt}\renewcommand{\arraystretch}{1.1}
\caption{\textbf{Card with accepted records only.} Accuracy (\%) on the SuperMemory-VQA questions with a card.}
\label{tab:reduced-card}
\begin{tabular}{@{}p{0.43\columnwidth}w{c}{0.19\columnwidth}w{c}{0.19\columnwidth}w{c}{0.19\columnwidth}@{}}
\toprule
\textbf{Answering input} & \shortstack{\textbf{Dense}\\\textbf{retrieval}} & \textbf{WorldMM} & \textbf{MERIT} \\
\midrule
Host alone & 34.5 & 49.2 & 56.4 \\
\hspace{0.9em}+\,reduced card & 53.8 & 55.9 & 60.2 \\
\rowcolor{gmrowcolor}\hspace{0.9em}+\,full card (\ours{}) & 55.1 & 57.1 & 63.0 \\
\bottomrule
\end{tabular}
\end{table}

\begin{figure}[!ht]
\centering\scriptsize
\begin{minipage}[t]{0.485\columnwidth}\centering
\includegraphics[width=\linewidth]{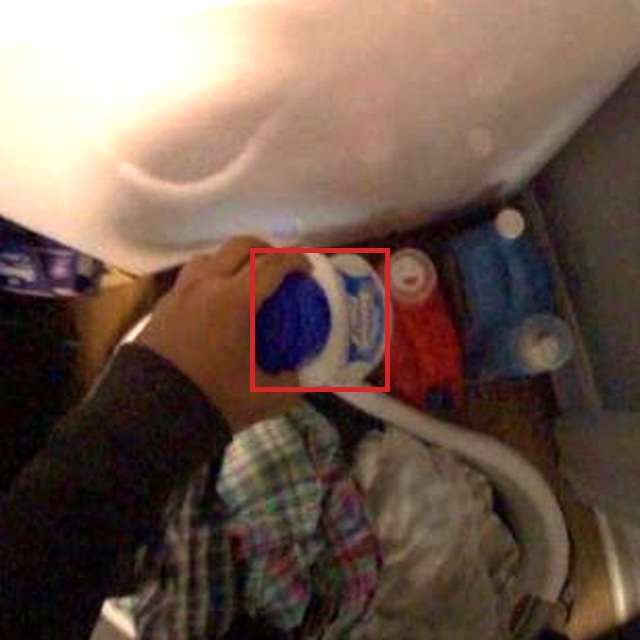}\par\vspace{1.5pt}
Gazed frame, object in the red box
\end{minipage}\hfill
\begin{minipage}[t]{0.485\columnwidth}\centering
\includegraphics[width=\linewidth]{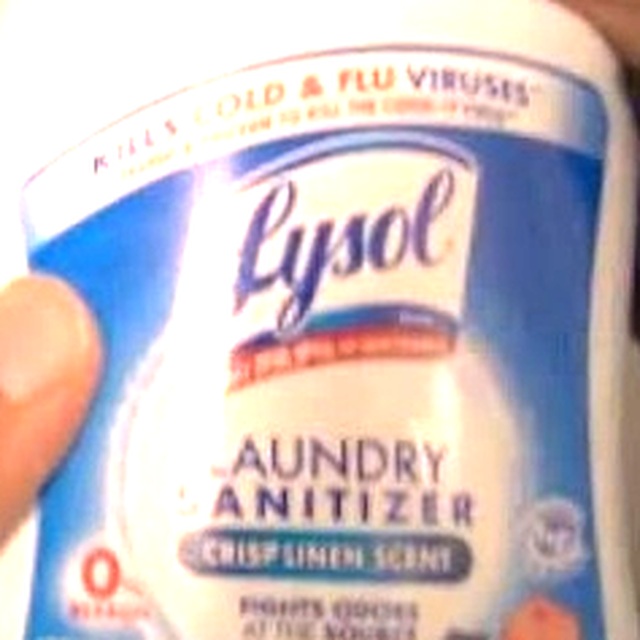}\par\vspace{1.5pt}
Tracked view 17.5\,s later, enlarged
\end{minipage}\par\vspace{4pt}
\begin{minipage}{\columnwidth}\raggedright\footnotesize
\textbf{Gazed frame alone:} ``Tide laundry detergent bottle'', no printed text.\par\vspace{1.5pt}
\textbf{With tracking:} ``Lysol Laundry Sanitizer'', printed text ``Lysol; LAUNDRY SANITIZER; CRISP LINEN SCENT; \mbox{KILLS COLD \& FLU VIRUSES}''.
\end{minipage}
\caption{\textbf{What tracking adds to a record.} The gazed frame shows a bottle of laundry sanitizer from above, and a tracked view shows its label. Below are the name and the printed text of the record written from each. The images are cropped and brightened for print.}
\label{fig:tracking-examples}
\end{figure}

\paragraph{Effect of tracking on accuracy.}
\label{app:tracking}
Figure~\ref{fig:tracking-examples} illustrates how the tracked views change the description of a record. To assess whether the richer descriptions also improve the answers, we rewrite every record of SuperMemory-VQA from the gazed frame alone and build cards from these records (Table~\ref{tab:tracking}). On the questions with a card, the tracked records improve the accuracy by 2.8 to 4.8 points, which is significant for dense retrieval and MERIT. On average over the hosts, the gain is most pronounced on detail questions. With the tracked records, the card also contains an accepted record at the annotated evidence for 54.4\% of the questions of Table~\ref{tab:evidence}, compared with 46.1\% without tracking. Tracking therefore both enriches the description of an object and extends its record in time.

\providecommand{\gmind}{\hspace{0.55em}}
\begin{table}[!ht]
\centering\footnotesize
\setlength{\tabcolsep}{0pt}\renewcommand{\arraystretch}{1.1}
\caption{\textbf{Records with and without tracking.} Accuracy (\%) on the SuperMemory-VQA questions with a card, by question group. $^{*}$ marks a significant difference from the card with the gazed frame only. Rows with tracked records are from the main evaluation. The mean averages the hosts for each question.}
\label{tab:tracking}
\begin{tabular}[t]{@{}p{0.400\columnwidth}w{l}{0.150\columnwidth}w{l}{0.140\columnwidth}w{l}{0.170\columnwidth}w{l}{0.140\columnwidth}@{}}
\toprule
 & \gmind \textbf{Detail} & \gmind \textbf{Time} & \gmind \textbf{Location} & \gmind \textbf{All} \\
Questions & \gmind 151 & \gmind 338 & \gmind 234 & \gmind 723 \\
\midrule
Dense retrieval & \gmind 29.8 & \gmind 38.0 & \gmind 32.5 & \gmind 34.5 \\
\hspace{0.9em}+\,card, gazed frame only & \gmind 51.7 & \gmind 52.5 & \gmind 46.8 & \gmind 50.5 \\
\rowcolor{gmrowcolor}\hspace{0.9em}+\,card, tracked records & \gmind 61.9$^{*}$ & \gmind 53.8 & \gmind 52.6 & \gmind 55.1$^{*}$ \\
WorldMM & \gmind 44.3 & \gmind 52.5 & \gmind 47.6 & \gmind 49.2 \\
\hspace{0.9em}+\,card, gazed frame only & \gmind 57.3 & \gmind 56.4 & \gmind 49.4 & \gmind 54.3 \\
\rowcolor{gmrowcolor}\hspace{0.9em}+\,card, tracked records & \gmind 62.7 & \gmind 56.2 & \gmind 54.7 & \gmind 57.1 \\
MERIT & \gmind 55.0 & \gmind 57.7 & \gmind 55.6 & \gmind 56.4 \\
\hspace{0.9em}+\,card, gazed frame only & \gmind 59.9 & \gmind 59.6 & \gmind 54.9 & \gmind 58.2 \\
\rowcolor{gmrowcolor}\hspace{0.9em}+\,card, tracked records & \gmind 66.9$^{*}$ & \gmind 62.9$^{*}$ & \gmind 60.7 & \gmind 63.0$^{*}$ \\
\midrule
Mean of the three hosts & \gmind 42.9 & \gmind 49.4 & \gmind 45.2 & \gmind 46.7 \\
\hspace{0.9em}+\,card, gazed frame only & \gmind 56.4 & \gmind 56.2 & \gmind 50.4 & \gmind 54.3 \\
\rowcolor{gmrowcolor}\hspace{0.9em}+\,card, tracked records & \gmind 63.9$^{*}$ & \gmind 57.6 & \gmind 56.0$^{*}$ & \gmind 58.4$^{*}$ \\
\bottomrule
\end{tabular}
\end{table}

\paragraph{Analysis of the ranking.}
\label{app:ranking}
To examine what each criterion of the ranking contributes, we compare variants of the ranking on two measures (Table~\ref{tab:ranking}). The first measure is the percentage of object queries with a relevant record among the 20 candidates, where a relevant record is a record of the queried object at the annotated evidence. The second concerns the requested information. For queries that request printed text, for example the brand printed on a box, it is the percentage of candidates that contain printed text. On SuperMemory-VQA, ranking with the object query finds a relevant record more often than ranking with the whole question. On EgoLifeQA, questions often refer to an object through the activity around it, which the description of a record does not contain. The object query therefore comes close to the whole question only when a record is matched together with its scene captions, as in the first criterion. The second criterion leaves this measure nearly unchanged and raises the percentage of candidates with printed text from about half to two thirds. A single weight for every field does not have this effect. The two criteria thus complement each other. The first finds the records of the queried object, and the second brings forward the records that hold the requested information.

\begin{table}[!ht]
\centering\footnotesize
\setlength{\tabcolsep}{0pt}\renewcommand{\arraystretch}{1.1}
\caption{\textbf{Analysis of the ranking.} \emph{Relevant record}: percentage of the object queries with a relevant record among the 20 candidates, on SuperMemory-VQA (SM, 552 queries) and EgoLifeQA (274 queries). \emph{Printed text}: for the 233 queries of SuperMemory-VQA that request printed text, percentage of the 20 candidates that contain printed text.}
\label{tab:ranking}
\begin{tabular}{@{}p{0.54\columnwidth}w{c}{0.09\columnwidth}w{c}{0.18\columnwidth}w{c}{0.19\columnwidth}@{}}
\toprule
 & \multicolumn{2}{c}{\textbf{Relevant record}} & \textbf{Printed text} \\
\cmidrule(lr){2-3}\cmidrule(l){4-4}
\textbf{Records ranked with} & SM & EgoLifeQA & SM \\
\midrule
the whole question & 66.7 & 58.4 & 51.0 \\
the object query, description only & 75.7 & 45.3 & 44.1 \\
\hspace{0.9em}+\,scene captions (first criterion) & 78.1 & 56.2 & 47.5 \\
\rowcolor{gmrowcolor}\hspace{0.9em}+\,second criterion (\ours{}) & 77.9 & 57.3 & 65.8 \\
\midrule
\ours{}, one weight for every field & 78.6 & 56.6 & 51.1 \\
\bottomrule
\end{tabular}
\end{table}

\paragraph{Question parser with open weights.}
\label{app:parser}
In the main evaluation, the object queries are extracted by Claude Opus. We also extract the object queries of SuperMemory-VQA with Qwen3.5-35B-A3B, a model with open weights, and build the cards in the same way for both parsers (Table~\ref{tab:parser}). With the open-weights parser, the accuracy changes by at most 1.6 points, and the change is not significant for any host. With this parser, every host remains significantly more accurate than alone. \ours{} therefore does not rely on a proprietary question parser.

\begin{table}[!t]
\centering\footnotesize
\setlength{\tabcolsep}{0pt}\renewcommand{\arraystretch}{1.1}
\caption{\textbf{Question parser with open weights.} Accuracy (\%) on the 1{,}023 SuperMemory-VQA questions, and the change in percentage points when the object queries are extracted by Qwen3.5-35B-A3B instead of Claude Opus.}
\label{tab:parser}
\begin{tabular}{@{}p{0.27\columnwidth}w{c}{0.15\columnwidth}w{c}{0.25\columnwidth}w{c}{0.33\columnwidth}@{}}
\toprule
 & \textbf{Alone} & \textbf{With \ours{}} & \shortstack{\textbf{Change with}\\\textbf{Qwen parser}} \\
\midrule
Dense retrieval & 40.4 & 54.9 & $-$1.6 \\
WorldMM & 53.9 & 59.4 & +0.7 \\
MERIT & 59.3 & 64.0 & $-$0.5 \\
\bottomrule
\end{tabular}
\end{table}

\paragraph{Timeline without the retrieval keys.}
\label{app:no-keys}
The timeline selects part of its observations by their relevance, which combines the time of the clip with the similarity of the question to the retrieval keys of MERIT and to clip descriptions (Section~\ref{app:method}). To examine whether the gain of dense retrieval and WorldMM depends on the keys of another host, we build the cards of SuperMemory-VQA again and select these observations by time alone. Compared with the cards of the main evaluation, the accuracy on all questions is 0.4 points higher for dense retrieval and 0.5 points lower for WorldMM. Neither difference is significant, and both hosts remain significantly more accurate than alone. Their gain on SuperMemory-VQA therefore does not rely on the retrieval keys of MERIT.

\subsection{Effect of gaze selection}
\label{app:selection}
\begin{figure*}[t]
\centering
\includegraphics[width=0.9\linewidth]{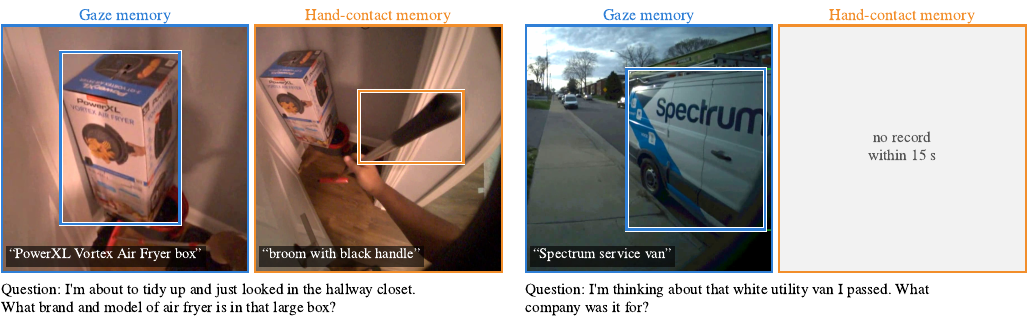}
\caption{\textbf{Objects that are only looked at.} Two of the 33 audited objects that the gaze memory covers and the hand-contact memory misses. Each pair shows a stored view of the gaze record, with the queried object outlined, beside the content of the hand-contact memory at the same moment. The frames are cropped and brightened for print.}
\label{fig:looked-only}
\end{figure*}

\paragraph{Coverage by question type.}
Table~\ref{tab:eval_selection_audit} reports the coverage of the main paper separately for each question type. For every type, the gaze memory and the exhaustive memory differ by at most one object. Over all question types, the gaze memory covers significantly more objects than the hand-contact, random-point and head-centre memories. For example, it covers 33 audited objects that the hand-contact memory misses, two of which are shown in Figure~\ref{fig:looked-only}. The hand-contact memory is closest to the gaze memory on Object Location, whose questions concern objects that the wearer places somewhere. Gaze selection thus matches exhaustive selection for every question type, whereas each of the other rules covers fewer objects for every type.

\begin{table}[!t]
\centering\footnotesize
\setlength{\tabcolsep}{0pt}\renewcommand{\arraystretch}{1.1}
\caption{\textbf{Coverage by question type.} Percentage of the visible objects that each memory covers, for Visual Recall (VR), Object Location (OL) and the other question types. The number of visible objects is given in parentheses.}
\label{tab:eval_selection_audit}
\begin{tabular}{@{}p{0.30\columnwidth}*{5}{w{c}{0.14\columnwidth}}@{}}
\toprule
\textbf{Selection rule} & \textbf{Records} & \shortstack{\textbf{All}\\(135)} & \shortstack{\textbf{VR}\\(49)} & \shortstack{\textbf{OL}\\(51)} & \shortstack{\textbf{Others}\\(35)} \\
\midrule
Exhaustive & 9{,}922 & 86.7 & 87.8 & 88.2 & 82.9 \\
\midrule
Random point & 6{,}142 & 68.9 & 75.5 & 60.8 & 71.4 \\
Head-centre & 4{,}056 & 58.5 & 61.2 & 60.8 & 51.4 \\
Hand contact & 1{,}775 & 64.4 & 53.1 & 78.4 & 60.0 \\
\rowcolor{gmrowcolor}Gaze (\ours{}) & 5{,}728 & 86.7 & 89.8 & 86.3 & 82.9 \\
\bottomrule
\end{tabular}
\end{table}

\begin{figure}[!ht]
\centering
\includegraphics[width=\linewidth]{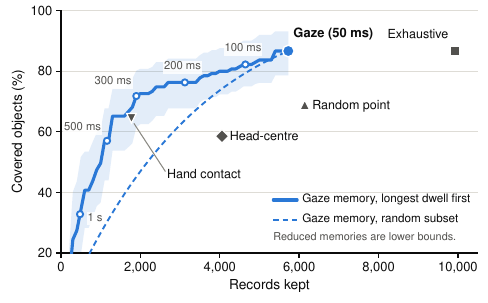}
\caption{\textbf{Coverage at higher dwell-time thresholds.} Percentage of the 135 visible objects that a memory covers. The solid line keeps the records of the gaze memory with the longest dwell (circles mark the thresholds), and the dashed line a random subset. The other marks show the complete memories of the other rules.}
\label{fig:dwell}
\end{figure}

\paragraph{Effect of the dwell-time threshold.}
\ours{} selects an object when its gaze dwell time reaches 50\,ms, a value between the minimum fixation durations used by I2MC (40\,ms)~\citep{hessels2017i2mc} and by Hooge et al.\ (60\,ms)~\citep{hooge2022fixation}. A higher threshold would yield a smaller memory, and we examine what it would cost by keeping only the records whose longest dwell reaches the threshold (Table~\ref{tab:dwell-threshold}). The cost in coverage is moderate (Figure~\ref{fig:dwell}). With a threshold of 300\,ms, the gaze memory of the control clips keeps a third of its records and still covers more visible objects than each of the hand-contact, head-centre and random-point memories covers in full. Brief looks nevertheless contribute evidence. Already at 200\,ms, significantly fewer questions have an accepted record whose track lies within 60 seconds of the annotated evidence, by 6.3 points on SuperMemory-VQA and 3.9 points on EgoLifeQA. The threshold of 50\,ms thus retains evidence that a higher threshold would discard.

\begin{table}[!ht]
\centering\footnotesize
\setlength{\tabcolsep}{0pt}\renewcommand{\arraystretch}{1.1}
\caption{\textbf{Effect of the dwell-time threshold} on SuperMemory-VQA (SM) and EgoLifeQA. The columns give the records kept, the visible objects of the control clips that the reduced gaze memory covers and the questions with an accepted record whose track lies within 60 seconds of the annotated evidence, in \%. The last measure counts every accepted record, whereas Table~\ref{tab:evidence} counts the records on the card. A value with $\geq$ is a lower bound, because a reduced memory can keep records that the audit did not rate. Gaze of EgoLifeQA is sampled at 10\,Hz, and every record there has a dwell of at least 100\,ms.}
\label{tab:dwell-threshold}
\begin{tabular}{@{}p{0.27\columnwidth}w{c}{0.10\columnwidth}w{c}{0.18\columnwidth}w{c}{0.15\columnwidth}w{c}{0.11\columnwidth}w{c}{0.19\columnwidth}@{}}
\toprule
 & \multicolumn{2}{c}{\textbf{Records kept}} & \textbf{Covered} & \multicolumn{2}{c@{}}{\textbf{Record at evidence}} \\
\cmidrule(lr){2-3}\cmidrule(l){5-6}
\textbf{Threshold} & SM & EgoLifeQA & \textbf{objects} & SM & EgoLifeQA \\
\midrule
\rowcolor{gmrowcolor}50\,ms (\ours{}) & 100 & 100 & 86.7 & 58.6 & 44.8 \\
100\,ms & 82.7 & 100 & $\geq$82.2 & 56.3 & 44.8 \\
200\,ms & 56.3 & 63.2 & $\geq$76.3 & 52.3 & 40.9 \\
300\,ms & 35.1 & 38.2 & $\geq$71.9 & 46.7 & 36.3 \\
500\,ms & 21.4 & 20.5 & $\geq$57.0 & 40.3 & 27.8 \\
\bottomrule
\end{tabular}
\end{table}

\paragraph{Robustness to gaze error.}
Eye trackers of wearable devices differ in accuracy and in sampling rate. To examine how the selection depends on both, we keep the segmented regions of the control clips and repeat the selection with perturbed gaze (Table~\ref{tab:gaze-robustness}). Of the 4{,}260 records from these regions, we count those that keep a selection within one second of the original. Records from point prompts, a quarter of the memory, would require new segmentation and are not counted. We also count the audited objects for which an accepted record keeps a selection. Of the 116 objects that the records from regions cover without perturbation, all remain covered under Gaussian noise of up to $4^\circ$ and at least 108 in every other setting. The objects rest on only 106 of these records, as one record can cover several of them. These 106 have a median dwell time of about 400\,ms, whereas the records that lose their selection stem from brief looks with a median below 100\,ms. The covered objects are thus largely retained under gaze errors of several degrees and at the 10\,Hz gaze rate of EgoLifeQA.

\begin{table}[!ht]
\centering\footnotesize
\setlength{\tabcolsep}{0pt}\renewcommand{\arraystretch}{1.1}
\caption{\textbf{Robustness to gaze error.} Records from regions of the control clips that keep a selection, and audited objects for which an accepted record keeps one. At 10\,Hz, the lowest value of the six sampling phases is given.}
\label{tab:gaze-robustness}
\begin{tabular}{@{}p{0.50\columnwidth}w{c}{0.25\columnwidth}w{c}{0.25\columnwidth}@{}}
\toprule
\textbf{Gaze} & \textbf{Records (\%)} & \textbf{Objects} \\
\midrule
No perturbation (reference) & 100.0 & 116 \\
\midrule
Constant offset of $1^\circ$ & 93.7 & 111 \\
\hphantom{Constant offset of} $2^\circ$ & 87.2 & 110 \\
\hphantom{Constant offset of} $4^\circ$ & 73.3 & 108 \\
\midrule
Gaussian noise (RMS) of $1^\circ$ & 96.6 & 116 \\
\hphantom{Gaussian noise (RMS) of} $2^\circ$ & 93.8 & 116 \\
\hphantom{Gaussian noise (RMS) of} $4^\circ$ & 87.9 & 116 \\
\midrule
Gaze sampled at 10\,Hz & 81.1 & 110 \\
\bottomrule
\end{tabular}
\end{table}

\begin{figure}[!ht]
\centering
\includegraphics[width=\linewidth]{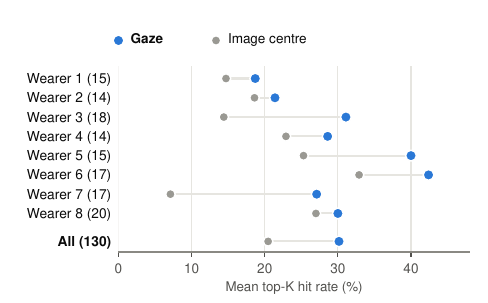}
\caption{\textbf{Gaze and image centre on eight wearers.} Mean hit rate of the object mentioned in a question among the $K$ tracked objects with the longest dwell, for $K\in\{1,2,3,5,10\}$, when the dwell is measured with gaze or with the image centre. The number of questions of each wearer is given in parentheses.}
\label{fig:gaze-wearers}
\end{figure}

\paragraph{Gaze and image centre on eight wearers.}
To examine whether gaze also indicates the objects of later questions for other wearers, we analyse eight wearers of SuperMemory-VQA, including the evaluated wearer. For each wearer, we sample 24 Visual Recall and Object Location questions. For 130 of these 192 questions, the mentioned object can be located in the annotated interval and matched to a tracked object. All objects in this interval are detected and tracked independently of gaze, and we order them by their gaze dwell time. For comparison, we also order them by the time during which the centre of the camera image rests on them. We then measure how often the mentioned \mbox{object} is among the first $K$ objects of each order, averaged over $K\in\{1,2,3,5,10\}$. This hit rate is 30.2\% with gaze and 20.5\% with the image centre, a significant difference (Figure~\ref{fig:gaze-wearers}). Gaze also outperforms the image centre for each of the eight wearers. These results suggest that gaze indicates the objects of later questions for the other wearers as well.

\subsection{Memory reduction with gaze dwell time}
\label{app:reduction}
\begin{figure}[!ht]
\centering
\includegraphics[width=\linewidth]{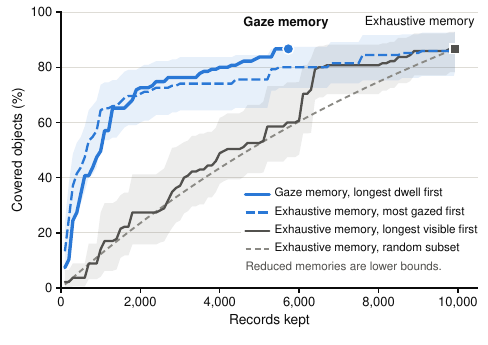}
\caption{\textbf{Coverage against the number of records.} Percentage of the 135 visible objects for which a reduced memory retains a record that the audit accepted. Blue lines order the records by gaze, and grey lines order them without it. Bands are 95\% intervals. The curves are lower bounds, because the audit did not rate every record of a memory.}
\label{fig:budget}
\end{figure}

\paragraph{Coverage at reduced memory size.}
Gaze dwell time also indicates which records of a memory to keep when the memory has to be smaller. We reduce a memory to a given number of records and measure its coverage again (Figure~\ref{fig:budget}). When the gaze memory is reduced to the records with the longest dwell times, 1{,}238 of its 5{,}728 records suffice to cover as many objects as the complete hand-contact and head-centre memories (Table~\ref{tab:eval_selection_audit}). Gaze dwell time is also informative within a memory that is built without gaze. We reduce the exhaustive memory to 1{,}000 records by keeping the records with the longest gaze dwell time, the records that remain visible longest, or a random subset. The reduction by gaze dwell time retains an accepted record for 64.4\% of the visible objects, compared with at most 14.1\% for the other two reductions. At equal memory size, selection by gaze dwell time therefore covers more of the objects that later questions ask about.

\begin{table}[!t]
\centering\footnotesize
\setlength{\tabcolsep}{0pt}\renewcommand{\arraystretch}{1.1}
\caption{\textbf{Accuracy at equal memory size.} Cards with accepted records only, built from the exhaustive memory reduced to 1{,}000 records. $^{*}$ marks an accuracy that is significantly higher than with every other reduction. The mean covers the three hosts on the 265 questions that all of them answer.}
\label{tab:budget-answers}
\begin{tabular}{@{}p{0.265\columnwidth}w{c}{0.14\columnwidth}w{c}{0.165\columnwidth}w{c}{0.13\columnwidth}w{c}{0.11\columnwidth}w{c}{0.19\columnwidth}@{}}
\toprule
 & \multicolumn{5}{c@{}}{\textbf{Accuracy (\%)}} \\
\cmidrule(l){2-6}
\textbf{Reduction} & \shortstack{Dense\\retrieval} & WorldMM & MERIT & Mean & \shortstack{MERIT\\(no frames)} \\
\midrule
None (host alone) & 30.5 & 45.8 & 57.0 & 44.5 & 40.8 \\
\midrule
Random subset & 40.6 & 51.5 & 57.1 & 49.9 & 47.6 \\
Longest visible & 39.7 & 49.8 & 61.5 & 50.4 & 48.7 \\
DINOv3 saliency & 41.2 & 52.1 & 57.9 & 50.5 & 48.5 \\
Image centre & 41.2 & 50.0 & 58.1 & 49.9 & 47.7 \\
\rowcolor{gmrowcolor}Longest gaze dwell & 49.8$^{*}$ & 55.3 & 60.2 & 55.2$^{*}$ & 56.4$^{*}$ \\
\bottomrule
\end{tabular}
\end{table}

\paragraph{Accuracy at equal memory size.}
\label{app:budget-answers}
We next examine whether this higher coverage also leads to more accurate answers. Two further reductions use the video alone. The first keeps the records with the highest visual saliency, the mean attention of the class token of DINOv3~\citep{dinov3_2025} inside the box of a record, summed over its frames. The second keeps the records whose boxes are close to the image centre, the direction of the head, in the most frames. Without an accepted record, a question gets no card and is answered by the host alone. The hosts answer the 266 questions about the control clips that have an object query (Table~\ref{tab:budget-answers}). Averaged over the three hosts, the reduction by gaze dwell time is significantly more accurate than each of the four other reductions, by 4.7 to 5.3 points. MERIT already sends almost one hundred video frames per question, and for this host the differences are not significant. When these frames are removed, the reduction by gaze dwell time is again significantly more accurate than every other reduction, by 7.7 to 8.8 points. This reduction then brings MERIT to about the accuracy that it reaches alone with all its frames, which also shows the efficiency of the visual evidence on the card (Table~\ref{tab:frames}). At equal memory size, selection by gaze dwell time therefore gives the highest accuracy on average.

\renewcommand{\dblfloatpagefraction}{0.9}
\providecommand{\gmqualtt}{\def\_{\makebox[0.6em]{\rule[-1.1pt]{0.5em}{0.45pt}}}\ttfamily\fontsize{6.9}{8.3}\selectfont\hyphenpenalty=10000\exhyphenpenalty=10000\everypar{\hangindent=1.2em\hangafter=1}}
\providecommand{\gmqualcheck}{\tikz[baseline=-0.1ex]\draw[line width=0.7pt,line cap=round,line join=round] (0,0.09)--(0.065,0.01)--(0.2,0.22);}%
\providecommand{\gmquallab}[1]{{\rmfamily\footnotesize #1}\par\vspace{1pt}}

\section{Discussion}
\label{app:limitations}
\paragraph{Questions asked by the wearer.}
The questions of SuperMemory-VQA and EgoLifeQA were not asked by the wearers. As in other egocentric benchmarks~\citep{grauman2022ego4d,egoschema2023,chandrasegaran2024hourvideo}, they were written by annotators or generated by language models after the recording~\citep{supermemoryvqa2026,egolife2025}. These questions reflect what a third party finds worth asking, which is not necessarily what the wearer wants to know. A wearer, in contrast, asks about what they noticed and what matters to them. People look at the objects that are relevant to their goals~\citep{landhayhoe2001,hayhoeballard2005}, and they remember the objects that they looked at~\citep{hollingworth2002,chun2007attention}. We therefore expect gaze selection to be even more beneficial when the questions come from the wearers. A benchmark of long recordings with questions from their wearers is a promising direction for future work.

\paragraph{Eye tracking on smart glasses.}
\ours{} relies on glasses with an eye tracker. Eye tracking is already available in research glasses such as Project Aria~\citep{projectaria2023,metaaria2gen2025} and in headsets such as Apple Vision Pro and Galaxy XR~\citep{applevisionpro2024,samsunggalaxyxr2025}. It is now being introduced in AR platforms and consumer glasses as well~\citep{qualcommar22024,jorjinj92026,qwenglasses2026}. Eye-tracking sensors have also become small and efficient enough for lightweight glasses. Recent image sensors for eye tracking measure 1.64\,mm on a side and consume less than 7.2\,mW at 30 frames per second~\citep{omnivisionog0tb2022,omnivisionog0tc2024}, and research prototypes based on event cameras~\citep{bonazzi2024retina} or photodiodes~\citep{li2017ligaze} require even less power. We therefore expect glasses with eye tracking to become more widely available.

\section{Qualitative examples}
\label{app:qualitative}

Figures~\ref{fig:qual-detail} to~\ref{fig:qual-failure} present three questions of Super\-Memory-VQA for which the card changes both answers of MERIT. The answers change from incorrect to correct in the first two examples and from correct to incorrect in the third.

\paragraph{A detail of an object.}
The question in Figure~\ref{fig:qual-detail} asks for the size printed on a box of aluminium foil. MERIT alone finds no size in its retrieved context and declines to answer. The card contains a record of this box, which the wearer looked at in an open drawer. The record states the printed size, and the close-up shows the number on the box. With the card, MERIT selects the correct size.

\paragraph{The location of an object.}
The question in Figure~\ref{fig:qual-location} asks where a package of batteries was placed. MERIT alone finds no evidence of the package in its retrieved context and declines to answer. The card contains a record of the package, which the wearer holds in the kitchen. Although the record does not state where the package was placed, the frame three seconds after the last observation shows the wearer reaching into the upper cabinet to the left of the microwave. With the card, MERIT selects this \mbox{cabinet}.

\paragraph{A failure.}
In Figure~\ref{fig:qual-failure}, the card changes a correct answer into an incorrect one. The memory contains two records of the same dash cam box. The verification accepts the record that follows the box to the shelf, although this record misreads the brand. The other record states the brand correctly, but the verification rejects it with the note that the box is held, and the card lists it as unverified. MERIT alone identifies the box from its own frames. With the card, it relies on the accepted record and selects the option that mentions no brand.

\onecolumn
\captionsetup{singlelinecheck=false}
\par\noindent\begin{minipage}{\textwidth}
\centering\setlength{\fboxsep}{0pt}\setlength{\fboxrule}{0.5pt}
\fcolorbox{black!45}{black!2}{\begin{minipage}{0.985\textwidth}
\colorbox{gmrowcolor}{\parbox{\linewidth}{\rule[-0.8ex]{0pt}{3.0ex}\hspace{5pt}\textbf{\footnotesize A detail of an object (Visual Recall)}}}\par\vspace{4pt}
\hspace*{5pt}\begin{minipage}{\dimexpr\linewidth-10pt}\raggedright\footnotesize\setlength{\parindent}{0pt}\setlength{\parskip}{0pt}
\input{figures/qualitative/q159_question}
\vspace{4pt}
\begin{minipage}[t]{0.70\linewidth}\raggedright\setlength{\parindent}{0pt}\setlength{\parskip}{0pt}\vspace{0pt}
\gmquallab{\textbf{MERIT} answers (D) and states}
{\gmqualtt\input{figures/qualitative/q159_alone}}\vspace{3pt}
\gmquallab{\textbf{Object-evidence card}, selected lines}
{\gmqualtt\input{figures/qualitative/q159_card}}\vspace{3pt}
\gmquallab{\textbf{MERIT\,+\,\ours{}} answers (C) and states}
{\gmqualtt\input{figures/qualitative/q159_with}}
\end{minipage}\hfill
\begin{minipage}[t]{0.27\linewidth}\centering\vspace{0pt}
\includegraphics[width=1.0\linewidth]{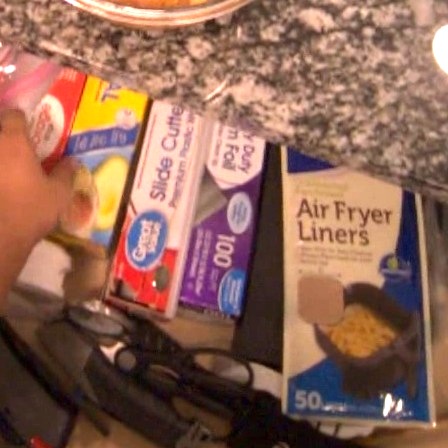}\par\vspace{1pt}{\scriptsize Close-up of the card}\par
\end{minipage}
\end{minipage}\par\vspace{4pt}
\end{minipage}}
\captionof{figure}{\textbf{A question about a detail.} The record states the size that is printed on the box, and the close-up shows the number. In this figure and the next two, the check mark indicates the correct option and [...] marks an omission inside a line. The images are brightened for print.}
\label{fig:qual-detail}
\end{minipage}\par\vspace{12pt}
\par\noindent\begin{minipage}{\textwidth}
\centering\setlength{\fboxsep}{0pt}\setlength{\fboxrule}{0.5pt}
\fcolorbox{black!45}{black!2}{\begin{minipage}{0.985\textwidth}
\colorbox{gmrowcolor}{\parbox{\linewidth}{\rule[-0.8ex]{0pt}{3.0ex}\hspace{5pt}\textbf{\footnotesize The location of an object (Object Location)}}}\par\vspace{4pt}
\hspace*{5pt}\begin{minipage}{\dimexpr\linewidth-10pt}\raggedright\footnotesize\setlength{\parindent}{0pt}\setlength{\parskip}{0pt}
\input{figures/qualitative/q369_question}
\vspace{4pt}
\begin{minipage}[t]{0.68\linewidth}\raggedright\setlength{\parindent}{0pt}\setlength{\parskip}{0pt}\vspace{0pt}
\gmquallab{\textbf{MERIT} answers (A) and states}
{\gmqualtt\input{figures/qualitative/q369_alone}}\vspace{3pt}
\gmquallab{\textbf{Object-evidence card}, selected lines}
{\gmqualtt\input{figures/qualitative/q369_card}}\vspace{3pt}
\gmquallab{\textbf{MERIT\,+\,\ours{}} answers (B) and states}
{\gmqualtt\input{figures/qualitative/q369_with}}
\end{minipage}\hfill
\begin{minipage}[t]{0.29\linewidth}\centering\vspace{0pt}
\includegraphics[width=0.78\linewidth]{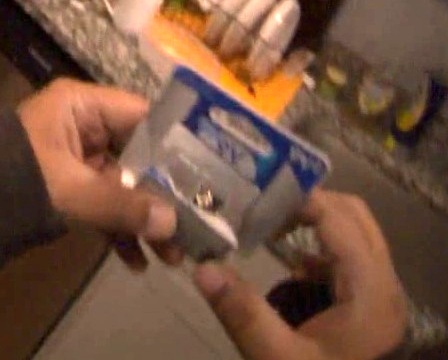}\par\vspace{1pt}{\scriptsize Close-up of the card}\par
\vspace{3pt}
\includegraphics[width=0.78\linewidth]{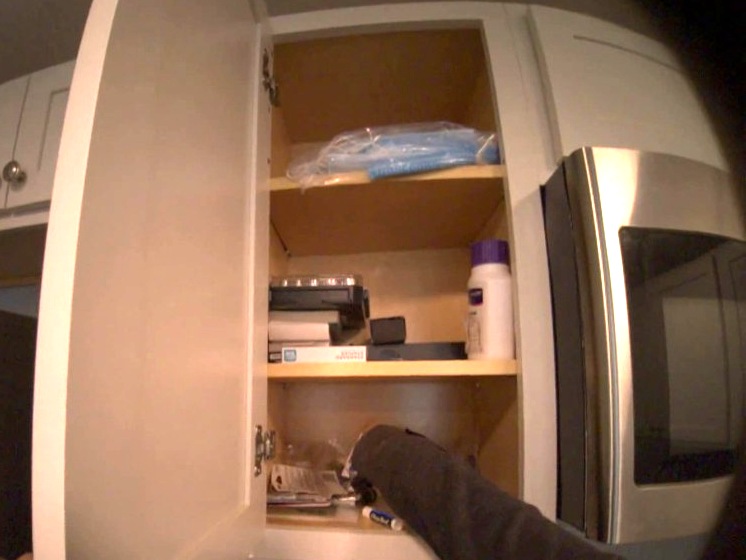}\par\vspace{1pt}{\scriptsize Three seconds after the last observation}\par
\end{minipage}
\end{minipage}\par\vspace{4pt}
\end{minipage}}
\captionof{figure}{\textbf{A question about a location.} The record shows the package in the hands of the wearer, and the frame after the last observation shows the wearer reaching into the cabinet to the left of the microwave. The images are cropped.}
\label{fig:qual-location}
\end{minipage}\par\vspace{12pt}
\par\noindent\begin{minipage}{\textwidth}
\centering\setlength{\fboxsep}{0pt}\setlength{\fboxrule}{0.5pt}
\fcolorbox{black!45}{black!2}{\begin{minipage}{0.985\textwidth}
\colorbox{gmrowcolor}{\parbox{\linewidth}{\rule[-0.8ex]{0pt}{3.0ex}\hspace{5pt}\textbf{\footnotesize A failure (In-Context Retrieval)}}}\par\vspace{4pt}
\hspace*{5pt}\begin{minipage}{\dimexpr\linewidth-10pt}\raggedright\footnotesize\setlength{\parindent}{0pt}\setlength{\parskip}{0pt}
\input{figures/qualitative/q205_question}
\vspace{4pt}
\begin{minipage}[t]{0.70\linewidth}\raggedright\setlength{\parindent}{0pt}\setlength{\parskip}{0pt}\vspace{0pt}
\gmquallab{\textbf{MERIT} answers (B) and states}
{\gmqualtt\input{figures/qualitative/q205_alone}}\vspace{3pt}
\gmquallab{\textbf{Object-evidence card}, selected lines}
{\gmqualtt\input{figures/qualitative/q205_card}}\vspace{3pt}
\gmquallab{\textbf{MERIT\,+\,\ours{}} answers (C) and states}
{\gmqualtt\input{figures/qualitative/q205_with}}
\end{minipage}\hfill
\begin{minipage}[t]{0.27\linewidth}\centering\vspace{0pt}
\includegraphics[width=0.8\linewidth]{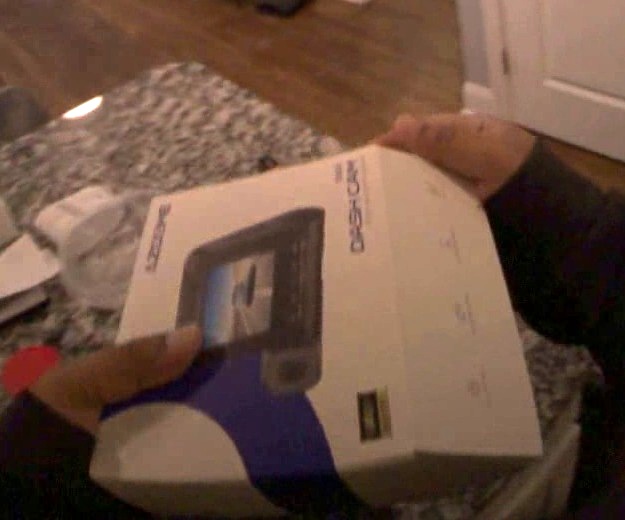}\par\vspace{1pt}{\scriptsize Close-up of the card}\par
\vspace{3pt}
\includegraphics[width=0.8\linewidth]{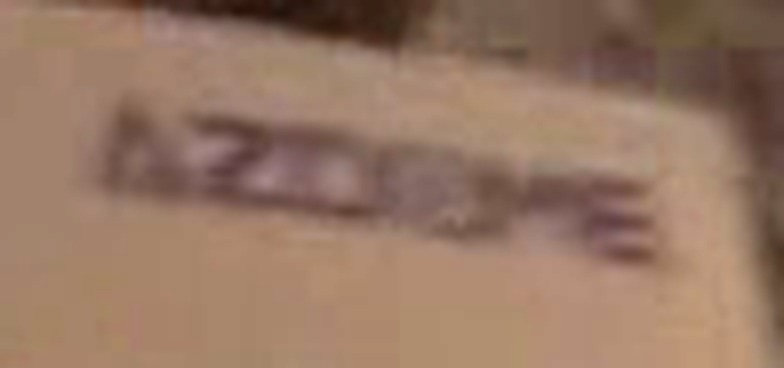}\par\vspace{1pt}{\scriptsize Brand on the box in the same video frame, enlarged}\par
\end{minipage}
\end{minipage}\par\vspace{4pt}
\end{minipage}}
\captionof{figure}{\textbf{A failure.} The accepted record misreads the brand of the box as iZOCUBE, and MERIT follows it. The lower image enlarges the brand in the video frame of the close-up and is not part of the card.}
\label{fig:qual-failure}
\end{minipage}\par\vspace{18pt}
\section{Prompts}
\label{app:prompts}
This section provides the prompts of the pipeline in the order of their use (Figures~\ref{fig:prompt_caption} to~\ref{fig:prompt_judge}), the instructions of the coverage audit (Figure~\ref{fig:prompt_coverage}) and the layout of the card (Figure~\ref{fig:prompt_card}). The automatic scene captions are generated with the captioning prompt of WorldMM~\citep{worldmm2025}. For the detailed captions (Section~\ref{app:ablations}), we extend this prompt with the description guidelines released with LLaVA-Video~\citep{llavavideo2024}. Following AuroraCap~\citep{auroracap2025}, we also request a minimum length of 300 words.

\providecolor{gmgainblue}{RGB}{23,74,133}
\ifdefined\gmpbox\else\newbox\gmpbox\fi
\def\gmpromptgap{30pt}
\def\gmpromptplace{\dimen0=\pagegoal\advance\dimen0-\pagetotal\advance\dimen0-\gmpromptgap\relax
\dimen2=\ht\gmpbox\advance\dimen2\dp\gmpbox
\ifdim\pagetotal>0pt\relax\ifdim\dimen2>\dimen0\relax\newpage\fi\fi
\addvspace{\gmpromptgap}\nointerlineskip\unvbox\gmpbox\par\penalty0\relax}
\par\penalty0\begingroup\setbox\gmpbox=\vbox\bgroup
{\vbox{{\hrule height 0.8pt}\nobreak\vspace{4pt}
\setlength{\abovecaptionskip}{0pt}\setlength{\belowcaptionskip}{0pt}\captionof{figure}{\textbf{Captioning prompts.} The prompt of the detailed scene captions. The blue lines are added to the captioning prompt of WorldMM~\citep{worldmm2025}, with which the automatic captions are generated. In the first blue line, only the word ``detailed'' is new. The request contains the frames of a clip and its transcript. One word that the original guideline gives in Chinese characters is transcribed in brackets.}
\label{fig:prompt_caption}
\par\nobreak\vspace{4pt}{\hrule height 0.4pt}}\nobreak\nointerlineskip\vspace{4pt}
\raggedright\leftskip=3pt\ttfamily\fontsize{8}{9.6}\selectfont\clubpenalty=0\widowpenalty=10000\interlinepenalty=0\def\_{\makebox[0.6em]{\rule[-1.1pt]{0.5em}{0.45pt}}}
\setlength{\parindent}{0pt}\setlength{\parskip}{0pt}\hyphenpenalty=10000\exhyphenpenalty=10000\everypar{\hangindent=1.2em\hangafter=1}
You are an expert video captioner.\par
\par\vspace{3pt}
You will receive a short video segment represented by ordered frames and optional transcript lines with timestamps.\par
\textcolor{gmgainblue}{Write a detailed caption describing both the visual content and the audible content of the segment.}\par
\par\vspace{3pt}
Guidelines:\par\nobreak
- Describe visible actions, people, objects, and environment.\par
- Include relevant speech, sounds, or audio events.\par
- Keep the caption factual and neutral.\par
- Do not mention frames, timestamps, or that the input came from frames.\par
- Avoid speculation about emotions or intentions unless clearly visible or stated in speech.\par
\textcolor{gmgainblue}{- Analyze the narrative progression implied by the sequence of frames, interpreting the sequence as a whole.}\par
\textcolor{gmgainblue}{- Note that since these frames are extracted from a clip, adjacent frames may show minimal differences. These should not be interpreted as special effects in the clip.}\par
\textcolor{gmgainblue}{- If text appears in the frames, you must describe the text in its original language and provide an English translation in parentheses. For example: [the word for book in Chinese characters] (book). Additionally, explain the meaning of the text within its context.}\par
\textcolor{gmgainblue}{- When referring to people, use their characteristics, such as clothing, to distinguish different people.}\par
\textcolor{gmgainblue}{- **IMPORTANT** Please provide as many details as possible in your description, including colors, shapes, and textures of objects, actions and characteristics of humans, as well as scenes and backgrounds.}\par
\textcolor{gmgainblue}{- The caption should be at least 300 words long.}\par
\par\vspace{3pt}
Output only the final caption text.\par
\par}\nobreak\vspace{4pt}{\hrule height 0.8pt}\egroup\gmpromptplace\endgroup
\par\penalty0\begingroup\setbox\gmpbox=\vbox\bgroup
{\vbox{{\hrule height 0.8pt}\nobreak\vspace{4pt}
\setlength{\abovecaptionskip}{0pt}\setlength{\belowcaptionskip}{0pt}\captionof{figure}{\textbf{Prompt of the record writer.} The request contains the identity views and the state views of one tracked object as labelled images, and the model returns all fields of the record in one call. In this listing and the next two, [...] marks an omitted example.}
\label{fig:prompt_writer}
\par\nobreak\vspace{4pt}{\hrule height 0.4pt}}\nobreak\nointerlineskip\vspace{4pt}
\raggedright\leftskip=3pt\ttfamily\fontsize{8}{9.6}\selectfont\clubpenalty=0\widowpenalty=10000\interlinepenalty=0\def\_{\makebox[0.6em]{\rule[-1.1pt]{0.5em}{0.45pt}}}
\setlength{\parindent}{0pt}\setlength{\parskip}{0pt}\hyphenpenalty=10000\exhyphenpenalty=10000\everypar{\hangindent=1.2em\hangafter=1}
You write the memory record of ONE tracked object, seen through a person's smart glasses.\par
You get two groups of views of the same tracked object.\par
Identity views V1..Vn, in time order: each is a close-up of the tracked region with everything outside it dimmed; the largest one is followed by the full frame with the region outlined by a thin green rectangle.\par
State views S1..Sm, in time order, each with its time in seconds: where the object is tracked you get the full frame with the object outlined (the last tracked view also has a dimmed close-up); where it is not tracked (it may have left the view, been put away or be hidden) you get the full frame only. The last state view usually comes 1.5 s after the track ends.\par
Identity rules:\par\nobreak
- Describe only what is inside the outlined region. Hands, people and neighbouring objects are context, not the subject.\par
- If the outlined region is a surface or a large background region (floor, wall, counter, cabinet front) rather than one object, set subject\_kind to \char34{}surface\_or\_region\char34{} and name the region; do not name a different object that lies outside it.\par
- If the outlined region shows only part of a larger object (a lid, handle, door, corner), name the whole object and say which part is visible.\par
- If different identity views show different objects, set same\_object\_in\_all\_views to false and list the views that disagree.\par
- Name the object as specifically as the pixels allow: brand plus object type when a brand is legible.\par
- printed\_text: only text printed on the outlined object, exactly as it appears (keep capitals, numbers and symbols), with the identity views it is read in. Mark text you can only partly read with legibility \char34{}partial\char34{}; leave out text you cannot read at all; never write the word \char34{}partial\char34{} as the text and never guess text you cannot see.\par
Rules for what happened to it (state views):\par\nobreak
- The camera moves with the person's head, so the whole scene shifts between views even when nothing moves. The object moved only if its place in the room changed (carried, or put somewhere else).\par
- \char34{}placed\char34{} is \char34{}yes\char34{} only if a state view shows the object being put down or put away, or resting at a new place after being carried. Otherwise \char34{}placed\char34{} is \char34{}no\char34{}: an object that stays where it is, or disappears without a visible release, is \char34{}no\char34{}.\par
\hspace*{1.2em}Never infer a placement from disappearance alone.\par
- destination: where it was put, as a relation plus a place, as specifically as a view shows (e.g. [...]); null when \char34{}placed\char34{} is \char34{}no\char34{}.\par
- last\_seen: the state view and where the object is last seen (e.g. \char34{}S5: held in hand in the hallway\char34{}).\par
- Use only what the views show.\par
Return one JSON object with exactly these keys:\par\nobreak
\{\char34{}subject\_kind\char34{}: \char34{}object\char34{} \textbar{}\allowbreak{} \char34{}surface\_or\_region\char34{} \textbar{}\allowbreak{} \char34{}person\_or\_body\_part\char34{} \textbar{}\allowbreak{} \char34{}unclear\char34{},\par
\hspace*{0.5em}\char34{}same\_object\_in\_all\_views\char34{}: true \textbar{}\allowbreak{} false,\par
\hspace*{0.5em}\char34{}disagreeing\_views\char34{}: [\char34{}V2\char34{}, ...],\par
\hspace*{0.5em}\char34{}name\char34{}: \char34{}short specific name\char34{},\par
\hspace*{0.5em}\char34{}aliases\char34{}: [\char34{}other names a person might use for it\char34{}],\par
\hspace*{0.5em}\char34{}category\char34{}: \char34{}general category\char34{},\par
\hspace*{0.5em}\char34{}attributes\char34{}: [\char34{}colour, material, shape, parts, contents, size\char34{}],\par
\hspace*{0.5em}\char34{}printed\_text\char34{}: [\{\char34{}text\char34{}: \char34{}exact text\char34{}, \char34{}views\char34{}: [\char34{}V1\char34{}], \char34{}legibility\char34{}: \char34{}clear\char34{} \textbar{}\allowbreak{} \char34{}partial\char34{}\}],\par
\hspace*{0.5em}\char34{}setting\char34{}: \char34{}where it is in the scene (surface, container, held in hand)\char34{},\par
\hspace*{0.5em}\char34{}moved\char34{}: \char34{}yes\char34{} \textbar{}\allowbreak{} \char34{}no\char34{} \textbar{}\allowbreak{} \char34{}unclear\char34{},\par
\hspace*{0.5em}\char34{}placed\char34{}: \char34{}yes\char34{} \textbar{}\allowbreak{} \char34{}no\char34{},\par
\hspace*{0.5em}\char34{}destination\char34{}: \char34{}relation + place, or null\char34{},\par
\hspace*{0.5em}\char34{}destination\_view\char34{}: \char34{}S1\char34{} \textbar{}\allowbreak{} ... \textbar{}\allowbreak{} null,\par
\hspace*{0.5em}\char34{}last\_seen\char34{}: \char34{}state view and where the object is last seen\char34{},\par
\hspace*{0.5em}\char34{}confidence\char34{}: \char34{}high\char34{} \textbar{}\allowbreak{} \char34{}medium\char34{} \textbar{}\allowbreak{} \char34{}low\char34{}\}\par
\par}\nobreak\vspace{4pt}{\hrule height 0.8pt}\egroup\gmpromptplace\endgroup
\par\penalty0\begingroup\setbox\gmpbox=\vbox\bgroup
{\vbox{{\hrule height 0.8pt}\nobreak\vspace{4pt}
\setlength{\abovecaptionskip}{0pt}\setlength{\belowcaptionskip}{0pt}\captionof{figure}{\textbf{Prompt of the question parser.} The request contains only the text of the question.}
\label{fig:prompt_parser}
\par\nobreak\vspace{4pt}{\hrule height 0.4pt}}\nobreak\nointerlineskip\vspace{4pt}
\raggedright\leftskip=3pt\ttfamily\fontsize{8}{9.6}\selectfont\clubpenalty=0\widowpenalty=10000\interlinepenalty=0\def\_{\makebox[0.6em]{\rule[-1.1pt]{0.5em}{0.45pt}}}
\setlength{\parindent}{0pt}\setlength{\parskip}{0pt}\hyphenpenalty=10000\exhyphenpenalty=10000\everypar{\hangindent=1.2em\hangafter=1}
You label a question about a wearer's egocentric video memory for evidence retrieval. Use ONLY the question text. Never guess brands, colors, object types or facts not written in the question, and never answer it.\par
Output JSON: \{\char34{}route\char34{}: \char34{}appearance\char34{}\textbar{}\allowbreak{}\char34{}event\char34{}\textbar{}\allowbreak{}\char34{}spoken\char34{}\textbar{}\allowbreak{}\char34{}unresolved\char34{}, \char34{}targets\char34{}: [\{\char34{}target\_id\char34{}: snake\_case, \char34{}appearance\_query\char34{}: \char34{}\textless{}the object in the words of the question, e.g. [...]\textgreater{}\char34{}\}], \char34{}units\char34{}: [\{\char34{}target\_id\char34{}: id or null, \char34{}requirement\_type\char34{}: one of text\_detail, appearance\_detail, observed\_location, latest\_location, placement\_event, state\_transition, event\_order, episode\_details, event\_count\_and\_sum, episode\_anchor, spoken\_fact, task\_or\_reminder\_memory, unresolved\_reference, \char34{}temporal\_scope\char34{}: one of none, episode\_named\_in\_question, before\_question\_cutoff, latest\_relevant\_location\_before\_cutoff, relative\_order, all\_events\_after\_stated\_boundary, unresolved, \char34{}predicate\_query\char34{}: \char34{}what must be observed, in one sentence\char34{}, \char34{}joint\_relation\char34{}: \char34{}none\char34{} or \char34{}ordered\_with\_other\_required\_events\char34{} or \char34{}align\_spoken\_event\_to\_visual\_activity\_timeline\char34{}, \char34{}required\_evidence\_modality\char34{}: \char34{}visual\char34{}\textbar{}\allowbreak{}\char34{}audio\_or\_transcript\char34{}\textbar{}\allowbreak{}\char34{}memory\_record\char34{}\textbar{}\allowbreak{}\char34{}unresolved\char34{}\}]\}.\par
Type meanings: text\_detail: printed text on the object must be read (brand, label, card text, date, price tag); appearance\_detail: a visible physical property of the object (color, size, material, count of parts); observed\_location: where the object was seen in a stated setting or episode (not its latest position); latest\_location: where the object is now / where it was left or stored last; placement\_event: a specific act of putting the object somewhere; state\_transition: a before/after change of the object (opened, emptied, moved, assembled); event\_order: the relative order of two or more visible actions involving objects; episode\_details: a specific detail of one named episode involving the object (which bills, which card); event\_count\_and\_sum: how many times a visible event happened, possibly with a sum; episode\_anchor: locating the named episode itself in time before other facts; spoken\_fact: the fact was said by someone; needs transcript or dialogue, not an object observation; task\_or\_reminder\_memory: a reminder, plan or task the wearer set or was told; unresolved\_reference: the question refers to something that cannot be identified from the question alone (this, that recipe on screen).\par
Rules: one target per distinct physical object named in the question; one unit per fact the answer needs; object units need a target and modality visual; spoken facts, reminders and unidentifiable references have target null; \char34{}where did I put/leave/store X\char34{} is latest\_location with scope latest\_relevant\_location\_before\_cutoff; order questions use event\_order with scope relative\_order and joint\_relation ordered\_with\_other\_required\_events for each ordered unit; questions naming a specific past episode use scope episode\_named\_in\_question; otherwise scope before\_question\_cutoff. Return only JSON.\par
\par}\nobreak\vspace{4pt}{\hrule height 0.8pt}\egroup\gmpromptplace\endgroup
\par\penalty0\begingroup\setbox\gmpbox=\vbox\bgroup
{\vbox{{\hrule height 0.8pt}\nobreak\vspace{4pt}
\setlength{\abovecaptionskip}{0pt}\setlength{\belowcaptionskip}{0pt}\captionof{figure}{\textbf{Prompt of the verification.} One request contains all candidate records of an object query. Angle brackets mark the parts that are filled in for each request.}
\label{fig:prompt_judge}
\par\nobreak\vspace{4pt}{\hrule height 0.4pt}}\nobreak\nointerlineskip\vspace{4pt}
\raggedright\leftskip=3pt\ttfamily\fontsize{8}{9.6}\selectfont\clubpenalty=0\widowpenalty=10000\interlinepenalty=0\def\_{\makebox[0.6em]{\rule[-1.1pt]{0.5em}{0.45pt}}}
\setlength{\parindent}{0pt}\setlength{\parskip}{0pt}\hyphenpenalty=10000\exhyphenpenalty=10000\everypar{\hangindent=1.2em\hangafter=1}
You verify candidate observations from a wearable camera's object memory for answering a question. You receive the QUESTION, the object phrase extracted from it, the observation requested, and candidates; each candidate has the text record the memory stored for it, a close-up crop and the full frame it was cut from. The stored name may use different words from the question ([...]). Judge from the pixels and the question. Return ONLY a JSON array with one element per candidate, in order, each \{\char34{}object\char34{}: \char34{}yes\char34{}\textbar{}\allowbreak{}\char34{}no\char34{}\textbar{}\allowbreak{}\char34{}unsure\char34{}, \char34{}evidence\char34{}: \char34{}yes\char34{}\textbar{}\allowbreak{}\char34{}no\char34{}\textbar{}\allowbreak{}\char34{}unsure\char34{}, \char34{}note\char34{}: \char34{}\textless{}2-8 words\textgreater{}\char34{}\}. \char34{}object\char34{}: the candidate is the object the question refers to (same instance, whatever it is called); \char34{}evidence\char34{}: this view shows something that helps answer the question (the object at its resting place, its state, legible text or values, or the carrier of the answer such as a receipt, label or screen).\par
\par\vspace{4pt}{\color{black!45}\hrule height 0.3pt}\vspace{4pt}
{\rmfamily\bfseries Request}\par\vspace{2pt}
QUESTION: {\rmfamily\itshape\color{black!55}$\langle$the question$\rangle$}\par
Object phrase: {\rmfamily\itshape\color{black!55}$\langle$the object of the object query$\rangle$}\par
Requested observation ({\rmfamily\itshape\color{black!55}$\langle$type of the requested observation$\rangle$}): {\rmfamily\itshape\color{black!55}$\langle$the observation that the answer needs$\rangle$}\par
Candidates follow; each has its stored record, a crop, then its full frame.\par
Candidate 1 record: {\rmfamily\itshape\color{black!55}$\langle$text of the record$\rangle$}   {\rmfamily\itshape\color{black!55}$\langle$close-up$\rangle$}   {\rmfamily\itshape\color{black!55}$\langle$full frame$\rangle$}\par
...\par
Return the JSON array with exactly {\rmfamily\itshape\color{black!55}$\langle$number of candidates$\rangle$} elements.\par
\par}\nobreak\vspace{4pt}{\hrule height 0.8pt}\egroup\gmpromptplace\endgroup
\par\penalty0\begingroup\setbox\gmpbox=\vbox\bgroup
{\vbox{{\hrule height 0.8pt}\nobreak\vspace{4pt}
\setlength{\abovecaptionskip}{0pt}\setlength{\belowcaptionskip}{0pt}\captionof{figure}{\textbf{Instructions of the LLM judge in the coverage audit.} Instruction (1) asks whether the mentioned object is visible at the annotated moment. Instruction (2) asks which candidate records show this object, first for the records whose description matches the object best and then for the remaining records. Instruction (3) asks for the confirmation of a single record. The lines that name files and the format of the reply are omitted.}
\label{fig:prompt_coverage}
\par\nobreak\vspace{4pt}{\hrule height 0.4pt}}\nobreak\nointerlineskip\vspace{4pt}
\raggedright\leftskip=3pt\ttfamily\fontsize{8}{9.6}\selectfont\clubpenalty=0\widowpenalty=10000\interlinepenalty=0\def\_{\makebox[0.6em]{\rule[-1.1pt]{0.5em}{0.45pt}}}
\setlength{\parindent}{0pt}\setlength{\parskip}{0pt}\hyphenpenalty=10000\exhyphenpenalty=10000\everypar{\hangindent=1.2em\hangafter=1}
{\rmfamily\bfseries (1) Visibility of the mentioned object}\par\nobreak\vspace{1pt}
Each sheet is one question about an object in a person's first-person (egocentric) video. Header: the question, the gold answer, the \char34{}asked object (parsed)\char34{} and the answer window (seconds). Below: four frames from the answer window in time order, labelled A, B, C, D.\par
\par\vspace{3pt}
Task per sheet: decide whether the ASKED OBJECT {\rmfamily---} the specific physical object instance the question is about (identify it from the question, the gold answer and the parsed description) {\rmfamily---} is visible in at least one of the four frames. A partial view counts if you can tell that it is that object. Do not answer \char34{}yes\char34{} for the place where the object would be, for a container that hides it, for a different instance of the same kind of object, or because the object must be there: you must see the object itself. If the question's premise is false (gold \char34{}This question can not be answered.\char34{}) still judge whether the parsed asked object itself appears. If the asked \char34{}object\char34{} is not a physical thing that can be seen (an event, an amount, an action), answer \char34{}no\char34{}.\par
Answer \char34{}yes\char34{}, \char34{}no\char34{} or \char34{}unclear\char34{}; use \char34{}unclear\char34{} sparingly, only when something in a frame might be the object and you cannot tell.\par
\par\vspace{3pt}
\par\vspace{3pt}{\color{black!45}\hrule}\vspace{4pt}
{\rmfamily\bfseries (2) Candidate records}\par\nobreak\vspace{1pt}
\par\vspace{3pt}
Each sheet is one question about an object in a person's first-person (egocentric) video. Header: the question, the gold answer, the \char34{}asked object (parsed)\char34{} and the answer window (seconds). Top row: two frames from the answer window. Below: up to 25 candidate tiles c01..c25, each a crop of the video around a candidate object (green box), labelled with its time offset from the window centre. The candidates come from several object memories, shuffled.\par
\par\vspace{3pt}
Task per sheet: list EVERY candidate whose green box shows the ASKED OBJECT {\rmfamily---} the specific physical object instance the question is about (identify it from the question, the gold answer and the window frames; a different view, partial view or different moment of the same instance counts; a different instance of the same kind of object does NOT count unless the question could refer to either; surfaces/regions or hands do not count). Also say whether the asked object is visible in the two window frames (yes / no / unclear). If the question's premise is false (gold \char34{}This question can not be answered.\char34{}) still judge whether the parsed asked object itself appears.\par
Be precise and consistent; zoom by re-reading if needed; use \char34{}unclear\char34{} sparingly.\par
\par\vspace{3pt}
\par\vspace{3pt}{\color{black!45}\hrule}\vspace{4pt}
{\rmfamily\bfseries (3) Confirmation of a single record}\par\nobreak\vspace{1pt}
\par\vspace{3pt}
Each sheet is one question about an object in a person's first-person (egocentric) video, and ONE candidate record of an object memory. Header: the question, the gold answer, the \char34{}asked object (parsed)\char34{} and the answer window (seconds). First row: four frames from the answer window in time order, labelled A to D. Second row: the candidate. On the left is the whole video frame of the candidate's stored view with a green box, and the header gives its time offset from the window centre. On the right is the same frame enlarged around the green box.\par
\par\vspace{3pt}
Task per sheet: decide whether the green box shows the ASKED OBJECT {\rmfamily---} the specific physical object instance the question is about (identify it from the question, the gold answer and the window frames; a different view, partial view or different moment of the same instance counts; a different instance of the same kind of object does NOT count unless the question could refer to either; surfaces/regions or hands do not count). If the question's premise is false (gold \char34{}This question can not be answered.\char34{}) still judge whether the parsed asked object itself appears in the green box. The sheets are a mix: some candidates show the asked object and some do not. Judge each sheet on its own.\par
Answer \char34{}yes\char34{}, \char34{}no\char34{} or \char34{}uncertain\char34{} (\char34{}uncertain\char34{} = it might be the object but you cannot confirm). Be precise and consistent; zoom by re-reading if needed; use \char34{}uncertain\char34{} sparingly.\par
\par}\nobreak\vspace{4pt}{\hrule height 0.8pt}\egroup\gmpromptplace\endgroup
\par\penalty0\begingroup\setbox\gmpbox=\vbox\bgroup
{\vbox{{\hrule height 0.8pt}\nobreak\vspace{4pt}
\setlength{\abovecaptionskip}{0pt}\setlength{\belowcaptionskip}{0pt}\captionof{figure}{\textbf{Card layout on SuperMemory-VQA.} A reading note and the time of the question are followed by one section per queried object and by the attention index. Angle brackets mark the parts that are filled in for each question. In the card, the last look at an object is the last stored view of its record, and the judge is the verification.}
\label{fig:prompt_card}
\par\nobreak\vspace{4pt}{\hrule height 0.4pt}}\nobreak\nointerlineskip\vspace{4pt}
\raggedright\leftskip=3pt\ttfamily\fontsize{8}{9.6}\selectfont\clubpenalty=0\widowpenalty=10000\interlinepenalty=0\def\_{\makebox[0.6em]{\rule[-1.1pt]{0.5em}{0.45pt}}}
\setlength{\parindent}{0pt}\setlength{\parskip}{0pt}\hyphenpenalty=10000\exhyphenpenalty=10000\everypar{\hangindent=1.2em\hangafter=1}
\# Object memory timeline (records of objects the wearer looked at, grouped by name (records with the same name or overlapping aliases are shown together: a grouping by name, not a verified identity) and ordered in time, inside the question's time scope; each moment shows the caption at that time; retrieved from the question only, before and independently of the searches)\par
How to read it: a moment time is when the object was looked at, not when an action happened; the order of actions comes from the captions, not from these times. Record places are coarse (a drawer, a cabinet, a counter, without saying which one); the captions and images name the furniture and the actions, so prefer them for which drawer or cabinet. Records marked \char34{}identity unverified\char34{} may be a different object of the same kind: use their moments and captions, not their names. A missing record is not evidence that the question cannot be answered; the retrieved video context may still show the object.\par
Question time: {\rmfamily\itshape\color{black!55}$\langle$day and time of the question$\rangle$}.\par
\#\# {\rmfamily\itshape\color{black!55}$\langle$object of the object query$\rangle$} {\rmfamily---} scope: today (this session and the same day) {\rmfamily\itshape\color{black!55}$\langle$or: all days before the question$\rangle$}\par
\#\#\# {\rmfamily\itshape\color{black!55}$\langle$name of the record$\rangle$} (also called: {\rmfamily\itshape\color{black!55}$\langle$other names$\rangle$}) {\rmfamily---} {\rmfamily\itshape\color{black!55}$\langle$n$\rangle$} record(s), {\rmfamily\itshape\color{black!55}$\langle$m$\rangle$} moment(s) \textbar{}\allowbreak{} appearance: {\rmfamily\itshape\color{black!55}$\langle$appearance$\rangle$} \textbar{}\allowbreak{} printed text: {\rmfamily\itshape\color{black!55}$\langle$printed text$\rangle$} \textbar{}\allowbreak{} uncertain: {\rmfamily\itshape\color{black!55}$\langle$reason, for a record that is marked as uncertain$\rangle$}\par
- [{\rmfamily\itshape\color{black!55}$\langle$day and time$\rangle$}] \textbar{}\allowbreak{} state: {\rmfamily\itshape\color{black!55}$\langle$state$\rangle$} \textbar{}\allowbreak{} where: {\rmfamily\itshape\color{black!55}$\langle$place$\rangle$} \textbar{}\allowbreak{} caption: {\rmfamily\itshape\color{black!55}$\langle$excerpt of the scene caption$\rangle$} \textbar{}\allowbreak{} dialogue: {\rmfamily\itshape\color{black!55}$\langle$dialogue of the caption$\rangle$}\par
  last seen {\rmfamily\itshape\color{black!55}$\langle$day and time$\rangle$} {\rmfamily---} {\rmfamily\itshape\color{black!55}$\langle$place$\rangle$}\par
\#\#\# looked-at records near this target, identity unverified (not confirmed by the judge as the asked object): {\rmfamily\itshape\color{black!55}$\langle$names of these records$\rangle$}\par
- [{\rmfamily\itshape\color{black!55}$\langle$day and time$\rangle$}] \textbar{}\allowbreak{} looked at: {\rmfamily\itshape\color{black!55}$\langle$name of the record$\rangle$} \textbar{}\allowbreak{} caption: {\rmfamily\itshape\color{black!55}$\langle$excerpt of the scene caption$\rangle$}\par
\#\# Also looked at in scope (attention index): the other objects the wearer's gaze selected in the question's time scope, the most looked-at ones in the order of their first look, with look spans, look counts and the recorded place; a time index of the activities around the asked moments, not evidence about the asked fact\par
- {\rmfamily\itshape\color{black!55}$\langle$name of an object$\rangle$}: {\rmfamily\itshape\color{black!55}$\langle$n$\rangle$} looks ({\rmfamily\itshape\color{black!55}$\langle$times$\rangle$}); place: {\rmfamily\itshape\color{black!55}$\langle$place$\rangle$}\par
\par\vspace{4pt}{\color{black!45}\hrule height 0.3pt}\vspace{4pt}
{\rmfamily\bfseries Images, each preceded by its label}\par\vspace{2pt}
[image {\rmfamily\itshape\color{black!55}$\langle$i$\rangle$} of {\rmfamily\itshape\color{black!55}$\langle$n$\rangle$} for record {\rmfamily\itshape\color{black!55}$\langle$record$\rangle$}, \char34{}{\rmfamily\itshape\color{black!55}$\langle$name$\rangle$}\char34{}] {\rmfamily\itshape\color{black!55}$\langle$day and time$\rangle$}: close-up cut from the record's largest tracked view (judge: {\rmfamily\itshape\color{black!55}$\langle$note of the verification$\rangle$})   {\rmfamily\itshape\color{black!55}$\langle$close-up$\rangle$}\par
[last look at \char34{}{\rmfamily\itshape\color{black!55}$\langle$name$\rangle$}\char34{}, {\rmfamily\itshape\color{black!55}$\langle$day and time$\rangle$}] the wearer's camera frame at that moment; the red box marks the object {\rmfamily---} the object is where the wearer was looking; read its place and surroundings from this frame   {\rmfamily\itshape\color{black!55}$\langle$camera frame with a box$\rangle$}\par
[3 s before the last look at \char34{}{\rmfamily\itshape\color{black!55}$\langle$name$\rangle$}\char34{}] the wearer's camera frame at that time, without a mark; read the surroundings and the furniture from it   {\rmfamily\itshape\color{black!55}$\langle$camera frame$\rangle$}\quad{\rmfamily (and the same 3 s after; location requests only)}\par
\par}\nobreak\vspace{4pt}{\hrule height 0.8pt}\egroup\gmpromptplace\endgroup

\par

%% file: sections/table_supp_card_parts.tex
\providecommand{\gmind}{\hspace{0.55em}}
\begin{table}[!ht]
\centering\footnotesize
\setlength{\tabcolsep}{0pt}\renewcommand{\arraystretch}{1.1}
\caption{\textbf{Card ablation for all hosts.} Accuracy (\%) on the SuperMemory-VQA questions with a card, by question group. For each host, every row adds one part of the card to the row above.}
\label{tab:card-parts}
\begin{tabular}[t]{@{}p{0.400\columnwidth}w{l}{0.150\columnwidth}w{l}{0.140\columnwidth}w{l}{0.170\columnwidth}w{l}{0.140\columnwidth}@{}}
\toprule
 & \gmind \textbf{Detail} & \gmind \textbf{Time} & \gmind \textbf{Location} & \gmind \textbf{All} \\
Questions & \gmind 151 & \gmind 338 & \gmind 234 & \gmind 723 \\
\midrule
Dense retrieval & \gmind 29.8 & \gmind 38.0 & \gmind 32.5 & \gmind 34.5 \\
\hspace{0.9em}+\,scene context of the card & \gmind 29.1 & \gmind 43.8 & \gmind 37.2 & \gmind 38.6 \\
\hspace{0.9em}+\,object descriptions & \gmind 59.6 & \gmind 52.7 & \gmind 46.4 & \gmind 52.1 \\
\rowcolor{gmrowcolor}\hspace{0.9em}+\,visual evidence & \gmind 61.9 & \gmind 53.8 & \gmind 52.6 & \gmind 55.1 \\
WorldMM & \gmind 44.3 & \gmind 52.5 & \gmind 47.6 & \gmind 49.2 \\
\hspace{0.9em}+\,scene context of the card & \gmind 49.7 & \gmind 50.3 & \gmind 46.8 & \gmind 49.0 \\
\hspace{0.9em}+\,object descriptions & \gmind 61.7 & \gmind 56.4 & \gmind 52.4 & \gmind 56.2 \\
\rowcolor{gmrowcolor}\hspace{0.9em}+\,visual evidence & \gmind 62.7 & \gmind 56.2 & \gmind 54.7 & \gmind 57.1 \\
MERIT & \gmind 55.0 & \gmind 57.7 & \gmind 55.6 & \gmind 56.4 \\
\hspace{0.9em}+\,scene context of the card & \gmind 53.6 & \gmind 58.7 & \gmind 52.6 & \gmind 55.7 \\
\hspace{0.9em}+\,object descriptions & \gmind 68.5 & \gmind 62.1 & \gmind 56.0 & \gmind 61.5 \\
\rowcolor{gmrowcolor}\hspace{0.9em}+\,visual evidence & \gmind 66.9 & \gmind 62.9 & \gmind 60.7 & \gmind 63.0 \\
\bottomrule
\end{tabular}
\end{table}

%% file: figures/qualitative/q159_question.tex
\textbf{Question.} I'm stirring the pot now and thinking about storing leftovers later. Do you remember the size printed on that box of aluminum foil I saw in the drawer earlier?\par\vspace{2pt}
(A) The size printed on the aluminum foil packaging was 200 sq ft.\par
(B) The size printed on the foil packaging was a standard amount.\par
\textbf{(C) The size printed on the aluminum foil packaging was 100 sq ft.}~\gmqualcheck{}\par
(D) This question can not be answered.\par

%% file: figures/qualitative/q159_alone.tex
There is no evidence in the text or visual descriptions of an aluminum foil box size being recorded or visible.\par

%% file: figures/qualitative/q159_card.tex
\#\# box of aluminum foil in the drawer {\rmfamily---} scope: all days before the question\par
\#\#\# Great Value Heavy Duty Aluminum Foil (also called: aluminum foil; foil; kitchen foil; tin foil) {\rmfamily---} 3 record(s), 3 moment(s) | appearance: purple and white box; rectangular; cardboard packaging; 100 sq ft | printed text: 100; Heavy Duty; Aluminum Foil; Slide Cut; Great Value; Slide Cutter; Great Value | uncertain: small in every view (largest box under 120 px), so the name and details may be wrong\par
- [DAY5 13:07:19] | where: inside the open kitchen drawer | caption: [...]\par
- [DAY5 13:33:09] | state: carried | where: held in hand over the open drawer | caption: [...]\par
[image 1 of 2 for record 15\_55\#9dceffa18c89, \char34{}Great Value Heavy Duty Aluminum Foil\char34{}] DAY5 13:33:12: close-up cut from the record's largest tracked view (judge: Great Value foil, 100 sq ft visible)\par

%% file: figures/qualitative/q159_with.tex
The \char34{}Object memory timeline\char34{} explicitly lists a record for \char34{}Great Value Heavy Duty Aluminum Foil\char34{} with the description \char34{}appearance: purple and white box; rectangular; cardboard packaging; 100 sq ft\char34{} and \char34{}printed text: 100\char34{}.\par

%% file: figures/qualitative/q369_question.tex
\textbf{Question.} I need to replace a battery. Where did I put the package of 9V batteries?\par\vspace{2pt}
(A) This question can not be answered.\par
\textbf{(B) You placed the package of 9V batteries inside the upper kitchen cabinet to the left of the microwave.}~\gmqualcheck{}\par
(C) You placed the package of 9V batteries inside one of the white upper cabinets in the kitchen area.\par
(D) You placed the package of 9V batteries inside the lower drawer of the kitchen island across from the stove.\par

%% file: figures/qualitative/q369_alone.tex
The provided context details various activities such as unpacking groceries, cleaning, cooking, and laundry, but there is no mention or visual evidence of the user handling or storing a package of 9V batteries in any of the described scenes.\par

%% file: figures/qualitative/q369_card.tex
\#\# package of 9V batteries {\rmfamily---} scope: today (this session and the same day)\par
\#\#\# GE 9V battery (also called: 9V battery; battery) {\rmfamily---} 1 record(s), 1 moment(s) | appearance: blue and white packaging; rectangular; plastic blister pack; cardboard backing | printed text: 9V\par
- [DAY1 14:41:30] | state: carried | where: held in hand in the kitchen | caption: [...]\par
[image 1 of 1 for record 1\_31\#5708d399678b, \char34{}GE 9V battery\char34{}] DAY1 14:41:40: close-up cut from the record's largest tracked view (judge: clear package of 9V batteries shown)\par
[3 s after the last look at \char34{}GE 9V battery\char34{}] the wearer's camera frame at that time, without a mark; read the surroundings and the furniture from it\par

%% file: figures/qualitative/q369_with.tex
The visual sequence associated with this record ends with an image showing a hand reaching into an open white upper cabinet. In this specific view, the microwave is visible immediately to the right of the cabinet, confirming the location as the upper kitchen cabinet to the left of the microwave.\par

%% file: figures/qualitative/q205_question.tex
\textbf{Question.} I'm putting away this black power cable. What electronic device box did I place on this exact same shelf earlier today?\par\vspace{2pt}
(A) You placed a white NETGEAR router box on that shelf.\par
\textbf{(B) You placed a white AZDOME dash cam box on that shelf.}~\gmqualcheck{}\par
(C) You placed a box for a camera on that shelf.\par
(D) This question can not be answered.\par

%% file: figures/qualitative/q205_alone.tex
The visual evidence in Image 3 of this round clearly shows the user holding a white box with the brand name \char34{}AZDOME\char34{} and an image of a dash cam on it.\par

%% file: figures/qualitative/q205_card.tex
\#\# electronic device box {\rmfamily---} scope: all days before the question\par
\#\#\# iZOCUBE Dash Cam box (also called: camera box; dash cam) {\rmfamily---} 1 record(s), 1 moment(s) | appearance: white and blue box; rectangular; cardboard; product packaging | printed text: iZOCUBE; DASH CAM | uncertain: some of its views may show another object\par
- [DAY1 14:43:36] | state: put down: on a wire shelf inside a closet | where: on a wire shelf inside a closet | caption: [...]\par
\#\#\# looked-at records near this target, identity unverified (not confirmed by the judge as the asked object): 9V battery; AZDOME dash cam box; Anker USB-C to USB-A cable; Cake box\par
- [DAY1 14:43:21] | looked at: AZDOME dash cam box | caption: [...]\par

%% file: figures/qualitative/q205_with.tex
The object memory timeline explicitly records an \char34{}iZOCUBE Dash Cam box\char34{} being put down on a wire shelf inside a closet at DAY1 14:43:36. [...] Choice (B) specifies an \char34{}AZDOME\char34{} box, which contradicts the visual evidence and memory record identifying the brand as \char34{}iZOCUBE\char34{}.\par